\documentclass[11pt]{article}

\usepackage[table]{xcolor}
\usepackage[preprint]{acl}

\definecolor{GrayBgDark}{RGB}{240,240,240}
\newcommand{\gain}[2]{\cellcolor{DeltaPos!#1}\ensuremath{+#2}}
\newcommand{\loss}[2]{\cellcolor{DeltaNeg!#1}\ensuremath{-#2}}
\definecolor{RQOneBg}{HTML}{E8F1FA}    %
\definecolor{RQTwoBg}{HTML}{EAF6EA}    %
\definecolor{RQThreeBg}{HTML}{FFF4E5}  %
\definecolor{RQFourBg}{HTML}{F3E5F5}   %
\definecolor{DeltaNeg}{HTML}{D96C68}
\definecolor{DeltaPos}{HTML}{6FBF95}

\usepackage{fontspec}
\usepackage{xeCJK}
\newCJKfontfamily\rarecjk{HaranoAjiMincho-Regular.otf}
\usepackage{amsmath,amssymb}
\usepackage{microtype}
\usepackage{graphicx}
\usepackage{pgfplots}
\pgfplotsset{compat=1.17}
\usepackage{booktabs}
\usepackage{multirow}
\usepackage[most]{tcolorbox}
\definecolor{PromptRed}{HTML}{8B2318}
\newtcolorbox{promptbox}[1]{enhanced,colback=white,colframe=PromptRed,colbacktitle=PromptRed,coltitle=white,fonttitle=\bfseries\normalsize,title={#1},boxrule=0.9pt,arc=2.5pt,left=5pt,right=5pt,top=4pt,bottom=4pt,before skip=7pt,after skip=7pt,fontupper=\small\ttfamily\raggedright}

\newcommand{\corpus}{Majstroj}

\newcommand{\rqone}{\colorbox{RQOneBg}{\textbf{RQ1:}}}
\newcommand{\rqtwo}{\colorbox{RQTwoBg}{\textbf{RQ2:}}}
\newcommand{\rqthree}{\colorbox{RQThreeBg}{\textbf{RQ3:}}}
\newcommand{\rqfour}{\colorbox{RQFourBg}{\textbf{RQ4:}}}

\title{Majstroj: Benchmarking Machine Translation from Classical Chinese\\
into Esperanto with Limited Parallel Data}

\author{Junhong Liang \\
  MBZUAI \\
  \texttt{junhong.liang@mbzuai.ac.ae} \\\And
  Bochuan Li \\
  Zaozhuang University \\
  \texttt{libochuan@uzz.edu.cn}}

\begin{document}
\maketitle

\begin{abstract}
Esperanto was designed as a neutral second language, and translation into it makes a text available to readers of many first languages on equal terms. Machine translation resources for Esperanto, however, pair it with European languages, and no public benchmark pairs it with Classical Chinese, a language that leaves implicit much of what Esperanto grammar must mark. We introduce \corpus{}, a benchmark of 6,194 parallel sentence groups from four foundational works of early Chinese philosophy, the \textit{Mozi}, \textit{Zhuangzi}, \textit{Mengzi} and \textit{Xunzi}, with published Esperanto translations by Teruhiro Sasaki, used with permission. On held-out chapters we compare zero-shot translation, pivot languages, preceding context, few-shot prompting and fine-tuning. Examples retrieved by their similarity to the source help every model far more than random examples, pivots or context, and the best retrieval setting outperforms every zero-shot system. Fine-tuning on the full training pool raises chrF++ above retrieval for all five language models tested. Quality also varies with the kind of writing: technical passages are hardest, and where the source omits a subject, systems agree with the translator's choice in only about a quarter of the passages. Restoring the omitted subjects before translation does not help.
\end{abstract}

\section{Introduction}
\label{sec:intro}

\begin{figure}[!t]
  \centering
  \includegraphics[width=\columnwidth]{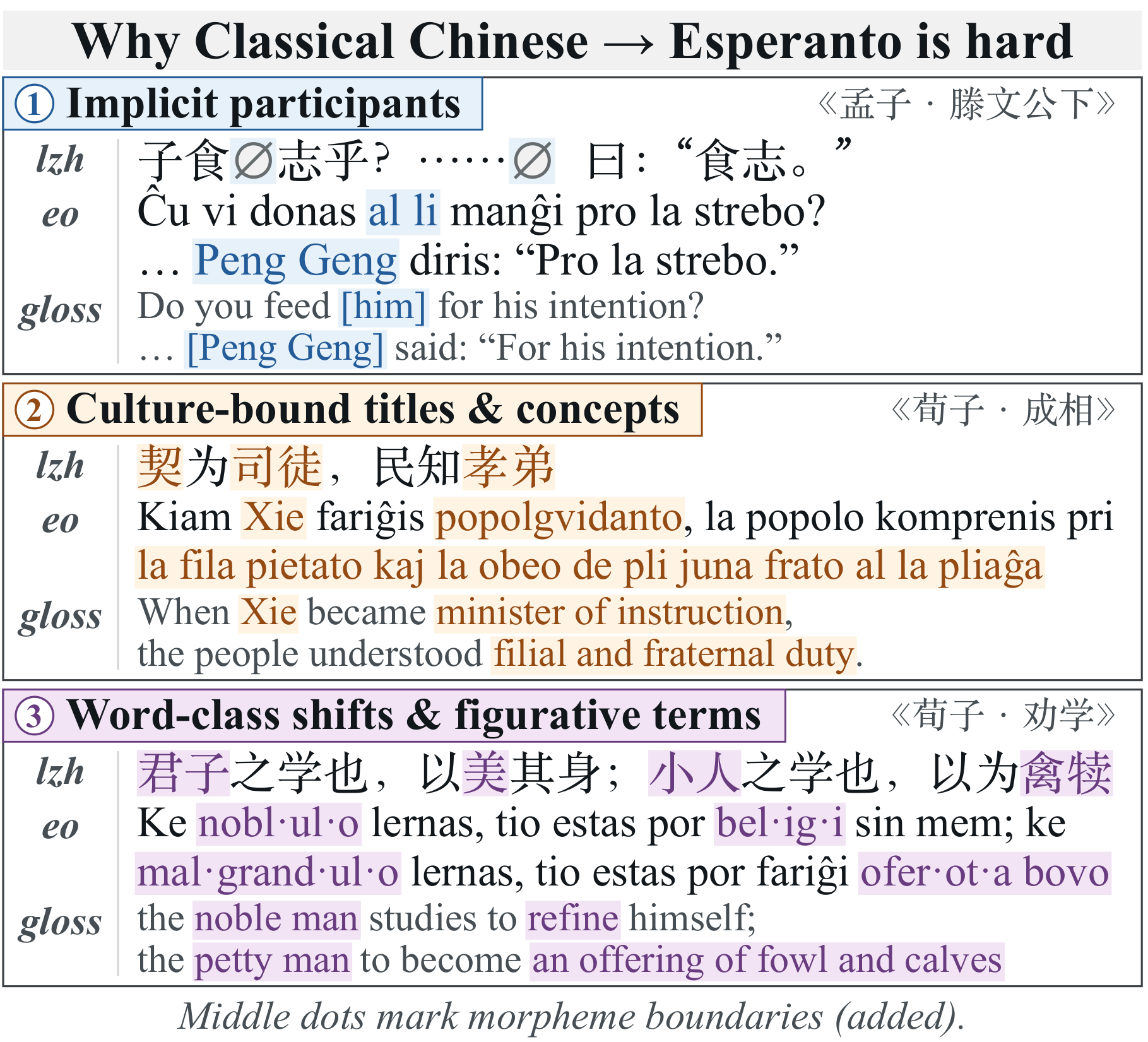}
  \caption{Three difficulties of translating Classical Chinese (lzh) into Esperanto (eo), shown with the published translation and an English gloss. $\varnothing$ marks an omitted participant, and highlights link source expressions to their renderings.}
  \label{fig:example}
\end{figure}

Esperanto was published in 1887 as a second language that belongs to no nation \citep{zamenhof1887}, and literary classics have been translated into it since its first decades \citep{greatrex2018virgil}. For early Chinese philosophy, an Esperanto translation lets Esperanto speakers of many first languages read the \textit{Mozi} or the \textit{Zhuangzi}, and so carries Chinese culture to readers around the world. Machine translation has so far paid little attention to this pair. Resources for Esperanto pair it with European languages \citep{poncelas2020literary,esperanto-mt-2026}, research on Classical Chinese targets Modern Chinese and English \citep{wang-etal-2023-evahan,guo2023erya}, and to our knowledge no public benchmark pairs the two.

The pair is hard because the two languages differ in how much a sentence must state (Figure~\ref{fig:example}). Classical Chinese has little inflection and often leaves participants, tense and number implicit \citep{hansen2025translation}, whereas Esperanto marks tense on every verb and number and the direct object on nouns \citep{bick2020esperanto}. In the first example, the source states neither whom the speaker feeds nor who replies, and the translator adds \textit{al li} `to him' and names Peng Geng. Culture-bound titles and concepts such as 司徒, an office for instructing the people, and 孝弟, filial and fraternal duty, have no Esperanto equivalent and need a derived word or a descriptive phrase. Words also shift word class or carry figurative meaning: 美 `beautiful' acts as a verb, rendered by derivation as \textit{bel{\textperiodcentered}ig{\textperiodcentered}i} `make beautiful', and 禽犊 `fowl and calves' stands for gifts, rendered as an ox to be offered. Each such choice commits the translation to one reading of the passage.

We address this gap with \corpus{} (Esperanto for `masters', after 诸子, the masters of the pre-Qin schools), a benchmark of 6,194 aligned sentence groups from Esperanto translations of the \textit{Mozi}, \textit{Zhuangzi}, \textit{Mengzi} and \textit{Xunzi}, all by one translator. We hold out complete chapters for testing and keep the remaining 5,069 groups as a pool of existing translations. Since the pool is small, the practical question is how best to use it.

We address four research questions.

\noindent\rqone{} How well do current systems translate Classical Chinese into Esperanto without examples or task-specific training?

\noindent\rqtwo{} How do pivot translation, preceding source context and prompting with random or retrieved examples compare with direct translation?

\noindent\rqthree{} How do fine-tuning gains depend on training size and exposure to other chapters of the same book?

\noindent\rqfour{} How does the style of a Classical Chinese passage relate to translation quality and the gains from different methods?

\paragraph{Contributions} Our contributions are threefold.
\begin{itemize}\setlength{\itemsep}{1pt}\setlength{\parskip}{0pt}\setlength{\topsep}{2pt}
\item \textbf{Data.} We introduce \corpus{}, to our knowledge the first Classical Chinese--Esperanto benchmark: 6,194 manually aligned and proofread sentence groups with chapter-level splits.
\item \textbf{Experiments.} We benchmark 23 zero-shot systems, compare pivoting, context and few-shot prompting on five large language models (LLMs), and fine-tune six models.
\item \textbf{Analysis.} We relate quality to text type and source features, and show that systems rarely match the translator's subjects where the source omits them.
\end{itemize}

\section{Related Work}
\label{sec:related}

\paragraph{Low-Resource Machine Translation}
LLMs translate well between high-resource languages, but the advantage does not extend to languages with little data. On the 204 languages of FLORES-200, GPT models fell behind conventional systems for 84\% of the languages, and resource level was the strongest predictor of the gap \citep{robinson-etal-2023-chatgpt}. GPT-4 also still trailed a commercial system, most clearly on low-resource languages \citep{zhu-etal-2024-multilingual}. Later work has followed two routes. The first collects parallel data and fine-tunes a multilingual model, as in French--Moor\'e translation, where NLLB fine-tuned on the training split of a corpus of about 83,000 sentence pairs performed best \citep{compaore-etal-2026-neural}. The second leaves the model unchanged and places resources in the prompt. Dictionaries, grammatical descriptions and parallel sentences have been tested for Zhuang, Manchu, Mambai, and for Mongolian in traditional script and Yi \citep{zhang-etal-2024-teaching,zhang-etal-2024-hire,pei-etal-2025-understanding,merx-etal-2024-low,lin-etal-2025-large}. Both of our languages have been studied mainly next to a high-resource partner. Classical Chinese has been translated into Modern Chinese and English \citep{wang-etal-2023-evahan,guo2023erya,alt2023-llm-a2m,chen2025poetmt,alp2025-metrics}. Esperanto has been paired with English, Spanish and Catalan, where NLLB performed best \citep{poncelas2020literary,esperanto-mt-2026}. We study the two together, and compare the fine-tuning and prompting routes on the same test chapters.

\paragraph{Learning from Translated Passages}
On the Kalamang benchmark MTOB \citep{tanzer2024mtob}, almost all of the gain from putting a grammar book in the prompt comes from its parallel examples \citep{aycock2024grammar}, and an ablation on Manchu found that dictionaries and well-chosen parallel examples helped while grammars hardly did \citep{pei-etal-2025-understanding}. Selecting examples by source overlap can improve on random sampling \citep{agrawal2023selection}, while gains from pivoting depend on the language pair and prompt \citep{pivot-related-2026}. Literary translation studies also find errors that persist with paragraph-level context \citep{thai2022exploring,karpinska2023large}. Translation difficulty also varies with genre and with the complexity of the text \citep{genres,difficulty,imperial-etal-2026-complexitymt}. We ask whether different kinds of writing within the same book benefit equally from the same examples or training data.

\section{\corpus{}}
\label{sec:corpus}

\begin{figure*}[!t]
  \centering
  \includegraphics[width=\textwidth]{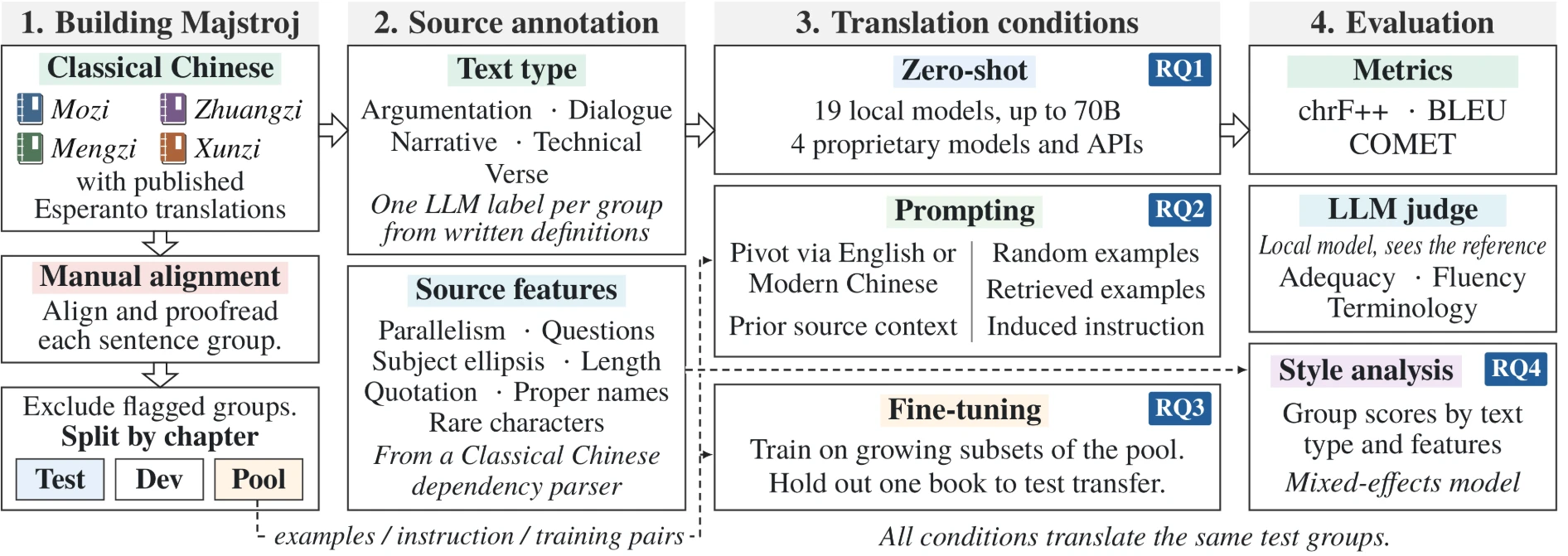}
  \caption{Overview of \corpus{} and the experiments. (1)~Building the benchmark (\S\ref{sec:alignment} and \S\ref{sec:splits}); (2)~annotating the Classical Chinese source (\S\ref{sec:style}); (3)~translation conditions for RQ1--RQ3 (\S\ref{sec:setup}); (4)~evaluation and the style analysis for RQ4 (\S\ref{sec:setup} and \S\ref{sec:results}). All conditions translate the same test groups, and the pool supplies examples, the induced instruction and training pairs.}
  \label{fig:design}
\end{figure*}

\corpus{} pairs Classical Chinese, the written language of the early philosophical works studied here, with Esperanto, a planned language with regular inflection and productive word formation \citep{greatrex2018virgil,bick2020esperanto}. Appendix~\ref{app:contrast} lists the main grammatical differences between the two languages, and Figure~\ref{fig:design} gives an overview of the benchmark and the experiments.

\subsection{Source Texts and Alignment}
\label{sec:alignment}
All four works (Table~\ref{tab:stats}) were translated by the late Teruhiro Sasaki, professor emeritus at Saitama University, who held a doctorate and was internationally recognised in the Esperanto community. Before publication, each translation was checked by a translation reviewer and by two to five proofreaders. All four translations have been published as books, and we use the text of the published translations with permission. The Classical Chinese texts use simplified characters and modern punctuation. Appendix~\ref{app:editions} lists the editions and translations.

\begin{table}[t]
\centering
\small
\setlength{\tabcolsep}{4pt}
\begin{tabular*}{\linewidth}{@{\extracolsep{\fill}}lrrrr@{}}
\toprule
\textbf{Text} & \textbf{Ch.} & \textbf{Groups} & \textbf{lzh chars} & \textbf{eo words} \\
\midrule
\textit{Mozi}     & 51 & 1,564 & 86,784 & 81,481 \\
\textit{Zhuangzi} & 33 & 1,227 & 73,490 & 71,639 \\
\textit{Mengzi}   & 14 &   829 & 43,801 & 41,434 \\
\textit{Xunzi}    & 32 & 2,574 & 80,182 & 80,339 \\
\midrule
\textbf{Total}    & 130 & 6,194 & 284,257 & 274,893 \\
\bottomrule
\end{tabular*}
\caption{The 6,194 groups of \corpus{} used in our experiments, after removing 496 groups flagged during alignment. We count punctuation in Classical Chinese and whitespace-delimited words in Esperanto.}
\label{tab:stats}
\end{table}

The Esperanto translations are aligned with the Classical Chinese source passage by passage, giving 3,690 parallel passages. Sentences rarely correspond one to one within a passage, because the translator often splits a long Classical Chinese sentence or joins several short ones. We therefore align at the level of the \emph{sentence group}, the smallest span whose first and last sentence boundaries coincide on both sides. The alignment was done by hand and then proofread. Annotators split both sides of each passage into sentences and merged adjacent sentences until the boundaries matched. A passage yields 1.8 groups on average, 6,690 in total. One quarter of the groups pair a single sentence with a single sentence, and the most frequent other patterns are two with two and one with two.

\paragraph{Human Verification}
The reviewers and proofreaders who checked each book before publication verified the translations themselves. During this work the annotators flagged 496 groups (7.4\%) whose reference they did not consider safe to score against. The main reasons are a source passage whose reading is still open (181 groups), a difference in meaning between source and translation (166), a translation that covers more or less text than the source (55), a character that needs checking against the edition (48) and a numeral that differs between the two sides (19). We exclude all flagged groups, which leaves the 6,194 groups of Table~\ref{tab:stats} (Appendix~\ref{app:splits}).

\subsection{Style Annotation}
\label{sec:style}
The four books do not contain one kind of writing. Sustained argument, dialogue, stories, verse and technical definitions alternate, often within a chapter. A single score per book therefore cannot show which kinds of passage a system translates poorly, and a translator who chooses between retrieval and fine-tuning needs to know whether a method helps the kind of passage at hand. The annotation uses only the Classical Chinese side, so the labels do not depend on any translation.

\paragraph{Text Type}
Gemini-3.8-Flash \citep{gemini38flash} assigns one of five labels per group (Table~\ref{tab:types}). It receives the book and chapter names, the preceding group's last 300 characters within that chapter when available, the current passage and the definitions.
A sustained argument by one speaker after an opening such as 孟子曰 counts as argumentation. A story containing speech counts as narrative.
Each group is labelled on its own, so an argument embedded in a dialogue keeps its own label. Appendix~\ref{app:style} lists the decision rules.

\begin{table}[t]
\centering
\small
\setlength{\tabcolsep}{3pt}
\begin{tabular*}{\linewidth}{@{\extracolsep{\fill}}lrrrrr@{}}
\toprule
\textbf{Type} & \textit{Mozi} & \textit{Zhuang.} & \textit{Meng.} & \textit{Xunzi} & \textbf{All} \\
\midrule
Argumentation & 770 & 761 & 534 & 2,196 & 4,261 \\
Dialogue & 79 & 155 & 166 & 57 & 457 \\
Narrative & 96 & 299 & 110 & 66 & 571 \\
Verse & 4 & 6 & 8 & 167 & 185 \\
Technical & 615 & 6 & 11 & 88 & 720 \\
\midrule
Total & 1,564 & 1,227 & 829 & 2,574 & 6,194 \\
\bottomrule
\end{tabular*}
\caption{Text types of the 6,194 unflagged groups in each book. Appendix~\ref{app:style} gives typical sources and an example of each type.}
\label{tab:types}
\end{table}

\paragraph{Stylistic Features}
We convert Classical Chinese to traditional script for parsing, split groups into clauses at punctuation and parse them with SuPar-Kanbun \citep{suparkanbun}, trained on the UD Classical Chinese Kyoto treebank \citep{yasuoka2019ud}.
We measure parallelism, subject ellipsis, questions, quotation formulae, rare characters, proper-name density and length.
For example, adjacent clauses with matching part-of-speech sequences of at least three tokens count as parallel. A verbal or adjectival predicate without a subject dependent provides a syntactic proxy for the subject omission described in Section~\ref{sec:intro}.

On 974 \textit{Mengzi} sentences from the treebank test split, F1 reaches 97.7 for proper nouns and 96.9 for subject ellipsis. Appendix~\ref{app:style} details feature definitions and parser performance.

\subsection{Translation Task and Data Splits}
\label{sec:splits}
Each input is one Classical Chinese sentence group, given without its text-type label, and each output is compared with the human translation of that group.

We assign whole chapters from each book to test (876 groups), development (249) and a shared pool for retrieval and fine-tuning (5,069). We keep near-parallel chapter series of the \textit{Mozi} together to reduce leakage (Appendix~\ref{app:splits}).

\section{Experimental Setup}
\label{sec:setup}
\begin{table*}[t]
\centering\small
\setlength{\tabcolsep}{4pt}
\renewcommand{\arraystretch}{1.07}
\begin{tabular*}{\textwidth}{@{\extracolsep{\fill}}lrrrrrrrrrr@{}}
\toprule
 & \multicolumn{3}{c}{\textbf{Metrics}} & \multicolumn{3}{c}{\textbf{Judge (1--5)}$^\dagger$} & \multicolumn{4}{c}{\textbf{chrF++ by book}} \\
\cmidrule(lr){2-4}\cmidrule(lr){5-7}\cmidrule(lr){8-11}
\textbf{System} & chrF++ & BLEU & COMET & Ad. & Fl. & Te. & \textit{Mozi} & \textit{Zhuangzi} & \textit{Mengzi} & \textit{Xunzi} \\
\midrule
\rowcolor{GrayBgDark}\multicolumn{11}{c}{\textbf{LLMs, up to 14B}} \\
NLLB-200-3.3B$^\ast$ & 22.2 & 2.3 & 55.9 & 1.23 & 2.79 & 1.95 & 23.5 & 22.9 & 22.0 & 19.2 \\
MADLAD-400-7B-MT$^\ast$ & 12.7 & 0.1 & 46.0 & 1.03 & 3.60 & 3.01 & 14.2 & 12.9 & 12.3 & 11.3 \\
Hy-MT3-7B & 34.0 & 7.1 & 74.7 & 3.60 & 3.51 & 3.66 & 34.5 & 35.6 & 33.5 & 31.0 \\
Xunzi-Qwen1.5-7B & 5.9 & 0.1 & 30.1 & 1.14 & 1.39 & 1.50 & 5.3 & 6.7 & 6.0 & 5.2 \\
Aya-23-8B & 12.7 & 0.5 & 36.1 & 1.08 & 1.48 & 1.36 & 12.1 & 12.6 & 14.1 & 11.4 \\
Llama-3.1-8B & 29.7 & 4.6 & 68.1 & 2.35 & 3.06 & 2.69 & 30.9 & 30.1 & 29.8 & 27.2 \\
Qwen3-8B & 28.9 & 4.5 & 65.3 & 2.25 & 2.72 & 2.39 & 30.4 & 29.4 & 28.1 & 26.9 \\
GLM-4-9B & 28.9 & 4.7 & 64.2 & 2.44 & 2.65 & 2.53 & 30.8 & 28.7 & 28.6 & 26.5 \\
Gemma-2-9B & 30.1 & 5.0 & 67.9 & 2.65 & 3.03 & 2.85 & 30.9 & 31.4 & 29.1 & 28.0 \\
Index-Translate-9B & \textbf{35.2} & \textbf{7.4} & \textbf{77.0} & \textbf{3.83} & \textbf{3.67} & \textbf{3.97} & \textbf{35.5} & \textbf{36.4} & \textbf{34.9} & \textbf{33.0} \\
Gemma-4-12B & 31.5 & 5.7 & 69.3 & 2.68 & 2.88 & 2.82 & 32.0 & 32.9 & 30.5 & 29.8 \\
Qwen3-14B & 31.7 & 5.7 & 70.0 & 2.62 & 3.07 & 2.65 & 32.7 & 32.8 & 31.2 & 29.1 \\
\rowcolor{GrayBgDark}\multicolumn{11}{c}{\textbf{LLMs, 27--70B}} \\
Qwen3.8-27B & 34.6 & 7.4 & 75.0 & 3.61 & 3.57 & 3.68 & 35.1 & 35.7 & 34.5 & 32.0 \\
Hy-MT3-30B-A3B & 35.2 & 7.4 & 75.7 & 3.81 & 3.56 & 3.81 & 35.7 & \textbf{36.9} & 34.6 & 32.4 \\
Gemma-4-31B & 34.0 & 6.8 & 74.5 & 3.51 & 3.32 & 3.49 & 34.3 & 35.8 & 33.5 & 31.0 \\
Qwen3-32B & 31.5 & 5.6 & 70.7 & 2.63 & 3.04 & 2.73 & 32.3 & 32.9 & 31.0 & 28.6 \\
Index-Translate-35B-A3B & \textbf{35.3} & \textbf{7.5} & \textbf{77.0} & \textbf{3.85} & \textbf{3.68} & \textbf{3.96} & \textbf{35.8} & 36.7 & \textbf{35.1} & \textbf{32.5} \\
Qwen4-35B-A3B & 33.6 & 6.0 & 73.5 & 3.17 & 3.00 & 3.09 & 34.1 & 35.3 & 33.0 & 30.9 \\
Llama-3.3-70B & 33.0 & 6.2 & 73.3 & 3.29 & 3.37 & 3.44 & 33.9 & 34.1 & 32.2 & 30.8 \\
\rowcolor{GrayBgDark}\multicolumn{11}{c}{\textbf{Proprietary models and APIs}} \\
Google Translate & 33.2 & 6.6 & 75.8 & 3.57 & \textbf{3.68} & 3.85 & 33.7 & 35.0 & 32.9 & 29.8 \\
DeepSeek-V4-Pro$^\ddagger$ & 36.8 & 8.9 & 77.1 & 3.97 & 3.55 & 3.99 & 37.8 & 38.1 & 35.8 & 34.3 \\
Gemini-3.8-Flash & 36.8 & 8.8 & \textbf{78.0} & \textbf{4.00} & 3.62 & \textbf{4.03} & 37.7 & 38.5 & 35.9 & 34.0 \\
Gemini Pro (latest) & \textbf{37.3} & \textbf{9.3} & 77.9 & 3.96 & 3.64 & 4.02 & \textbf{38.2} & \textbf{38.9} & \textbf{36.2} & \textbf{34.6} \\
\bottomrule
\end{tabular*}
\caption{Zero-shot translation from Classical Chinese into Esperanto. COMET is COMET-22 multiplied by 100. $^\dagger$Mean ratings from 1 to 5 for adequacy (Ad.), fluency (Fl.) and terminology (Te.) by GPT-OSS-120B, which sees the reference (Appendix~\ref{app:judge}). $^\ast$Encoder--decoder translation models. $^\ddagger$Open weights, used through the provider's API. Bold marks the best score in each group. The last four columns report corpus chrF++ on the test chapters of each book.}
\label{tab:main_results}
\end{table*}

\paragraph{Translation Conditions}
In the zero-shot condition we compare 23 systems in three groups. (1)~\textit{LLMs up to 14B}: Qwen3-8B and 14B \citep{yang2025qwen3}, Llama-3.1-8B \citep{llama31}, Gemma-2-9B \citep{gemmatwo}, Gemma-4-12B \citep{gemmafour}, GLM-4-9B \citep{glmfour}, Aya-23-8B \citep{aya} and the Classical Chinese model Xunzi \citep{xunzi}, together with the translation models NLLB-200-3.3B \citep{nllb2022}, MADLAD-400-7B \citep{kudugunta2023madlad}, Hy-MT3-7B \citep{zheng2026hymt3} and Index-Translate-9B \citep{indextranslate2026}. (2)~\textit{LLMs of 27--70B}: Qwen3-32B, Qwen3.8-27B \citep{qwen38}, Qwen4-35B-A3B \citep{qwen4}, Gemma-4-31B, Llama-3.3-70B \citep{llama33}, Hy-MT3-30B-A3B and Index-Translate-35B-A3B. (3)~\textit{Proprietary models and APIs}: Gemini-3.8-Flash \citep{gemini38flash}, Gemini Pro \citep{geminiteam2023}, DeepSeek-V4-Pro \citep{deepseekv4} and Google Translate. Groups 1 and 2 run locally.

Five LLMs (Qwen3-8B, Llama-3.1-8B, Qwen3.8-27B, Gemma-4-31B and Llama-3.3-70B) are then tested with changes to the prompt: a pivot through Modern Chinese or English, up to five examples from the pool, chosen at random or by similarity of the source, and one, two or four preceding source groups as context. We retrieve with BM25 \citep{robertson2009bm25}, with Qwen3-Embedding-4B \citep{qwen3embedding} and with a hybrid of the two; \textit{retrieval} means BM25 unless stated otherwise. For four large open-weight models we also test an instruction that a model induces from the pool. Finally, we fine-tune NLLB and the five LLMs on 500, 1,000, 2,500 and all 5,069 groups of the pool, and Qwen3-8B with one book held out. Appendix~\ref{app:setup} gives the details of every condition.

\paragraph{Evaluation}
Our primary metric is corpus chrF++ \citep{popovic-2015-chrf,chrfplus}, which gives partial credit when two Esperanto words share a stem but differ in their endings. We also report BLEU \citep{papineni-etal-2002-bleu} and COMET-22 \citep{rei-etal-2022-comet}. A locally run GPT-OSS-120B, given the source and the reference, rates each output for adequacy, fluency and terminology (Appendix~\ref{app:judge}). To protect the translations' copyright, all scoring runs locally.

\paragraph{Source Style}
To compare writing styles, we translate all 6,194 groups with three zero-shot models and fit a linear mixed-effects model to group-level chrF++ \citep{bates2015lme4}, with text type, book, system and seven standardised features as fixed effects and a random intercept for each chapter. To compare gains across styles, we fit a text type by method interaction on the test groups.

\section{Results and Analysis}
\label{sec:results}

\begin{table*}[t]
\centering\footnotesize
\setlength{\tabcolsep}{2.5pt}
\renewcommand{\arraystretch}{1.15}
\begin{tabular*}{\textwidth}{@{\extracolsep{\fill}}lrrrrrrrrrrrrr@{}}
\toprule
 & & \multicolumn{4}{c}{\textbf{Pivot}} & \multicolumn{8}{c}{\textbf{Up to five example translations}} \\
\cmidrule(lr){3-6}\cmidrule(l){7-14}
 & & \multicolumn{2}{c}{Mod.\ Chinese} & \multicolumn{2}{c}{English} & \multicolumn{2}{c}{Random} & \multicolumn{2}{c}{BM25} & \multicolumn{2}{c}{Embedding} & \multicolumn{2}{c}{Hybrid} \\
\textbf{Model} & Direct & Score & $\Delta$ & Score & $\Delta$ & Score & $\Delta$ & Score & $\Delta$ & Score & $\Delta$ & Score & $\Delta$ \\
\midrule
Qwen3-8B & 28.9 & 29.7 & \gain{14}{0.8} & 31.0 & \gain{22}{2.1} & 30.2 & \gain{17}{1.3} & 34.4 & \gain{43}{5.5} & 33.7 & \gain{38}{4.8} & \textbf{34.6} & \gain{44}{5.7} \\
Llama-3.1-8B & 29.7 & 29.0 & \loss{14}{0.7} & 30.5 & \gain{14}{0.8} & 31.0 & \gain{17}{1.3} & \textbf{35.0} & \gain{41}{5.3} & 34.4 & \gain{38}{4.7} & \textbf{35.0} & \gain{41}{5.3} \\
Qwen3.8-27B & 34.6 & 34.4 & \loss{11}{0.2} & 34.4 & \loss{11}{0.2} & 35.3 & \gain{14}{0.7} & \textbf{38.2} & \gain{31}{3.6} & \textbf{38.2} & \gain{31}{3.6} & 37.6 & \gain{28}{3.0} \\
Gemma-4-31B & 34.0 & 33.7 & \loss{11}{0.3} & 33.7 & \loss{11}{0.3} & 35.5 & \gain{19}{1.5} & 38.7 & \gain{38}{4.7} & 38.5 & \gain{37}{4.5} & \textbf{38.9} & \gain{39}{4.9} \\
Llama-3.3-70B & 33.0 & 32.0 & \loss{16}{1.0} & 33.2 & \gain{11}{0.2} & 33.9 & \gain{15}{0.9} & 37.2 & \gain{35}{4.2} & 36.8 & \gain{32}{3.8} & \textbf{37.3} & \gain{35}{4.3} \\
\bottomrule
\end{tabular*}
\caption{Test chrF++ of prompting strategies. The last three retrieve examples by similarity to the source: Embedding uses Qwen3-Embedding-4B, and Hybrid fuses its ranking with that of BM25. Each $\Delta$ is the change from direct translation, computed from the displayed scores. Bold marks the best score of each model.}
\label{tab:rq2}
\end{table*}

\paragraph{\rqone{} Zero-Shot Translation}
Gemini Pro achieves the highest zero-shot score with 37.3 chrF++, followed by Gemini-3.8-Flash and DeepSeek-V4-Pro at 36.8 (Table~\ref{tab:main_results}). Its lead over DeepSeek-V4-Pro is not significant in a chapter-level paired bootstrap (Appendix~\ref{app:inference}). Google Translate reaches only 33.2, below seven of the models we run locally.

Among the models we run locally, the recent translation models Index-Translate-35B-A3B (35.3), Hy-MT3-30B-A3B (35.2) and Index-Translate-9B (35.2) lead. The 9B model scores significantly higher than Qwen3.8-27B (34.6), the best general-purpose LLM we run and three times its size. The general-purpose LLMs up to 14B score between 28.9 and 31.7, except Aya-23-8B (12.7). Older translation models do far worse: NLLB reaches 22.2 and MADLAD-400 12.7. The strength of NLLB on European languages paired with Esperanto \citep{esperanto-mt-2026} does not carry over. Pre-training on classical texts is not enough either, as Xunzi reaches only 5.9.

All 23 systems score lowest on the \textit{Xunzi}. COMET-22 correlates with chrF++ at $r=0.97$ across the 43 zero-shot and prompting conditions.

\paragraph{\rqtwo{} Pivoting, Examples and Context}
Retrieving examples produces the largest improvement for every model (Table~\ref{tab:rq2}). With BM25, gains range from 3.6 to 5.5 chrF++ points, compared with 0.7 to 1.5 for random examples. Both draw on the same translations, so which examples a model sees matters more than having examples at all. How they are retrieved matters less: for each model the three methods lie within 0.9 points, and neither embeddings nor the hybrid improves significantly on BM25 (Appendix~\ref{app:setup}). Gemma-4-31B with the hybrid reaches 38.9, the best result without fine-tuning.

Pivoting through Modern Chinese lowers the score in four of five comparisons. English helps three models, most clearly Qwen3-8B ($+2.1$).

Preceding context helps much less than examples (Table~\ref{tab:context} in Appendix~\ref{app:context}). Qwen3.8-27B and Gemma-4-31B gain 0.3 to 0.5 points with one to four preceding groups, and the chapter-bootstrap intervals of these gains exclude zero. Llama-3.3-70B does not change. The two 8B models lose up to 1.5 points because they often translate the context as well. Their outputs are about 20\% longer than the references with context and of equal length without it.

Context also brings the subjects only slightly closer to the translator's: Qwen3.8-27B chooses the same subject pronouns in 30\% of the 575 test groups whose reference has one without context and in 32--33\% with it.

\paragraph{An Instruction Induced from the Pool}
Can the pool instead be summarised once, in the instruction? GPT-OSS-120B reads 960 translated groups from the pool in batches, notes the translator's conventions and merges the notes into seven rules and a glossary of 31 terms (Appendix~\ref{app:induced}). We add the rules, the glossary or both to the direct prompt of four large open-weight models.

The rules raise the score of three models by 0.6 to 1.2 points (Table~\ref{tab:induced_dev}), which is more than preceding context and about a quarter of the gain from retrieval. The glossary alone adds 0.4 to 0.7. GPT-OSS-120B loses 1.7 points with the rules, and its outputs become a quarter longer. A description of the translator's habits therefore recovers only a small part of what the nearest examples provide.

\paragraph{\rqthree{} Fine-Tuning and Few-Shot Prompting}
Fine-tuning on the full pool gives every model its highest chrF++ (Table~\ref{tab:ft}). It beats retrieval by 1.5 to 3.0 points for all five LLMs, and every 95\% interval excludes zero. Qwen3.8-27B reaches 40.9, the highest score in our experiments. The 8B models gain more over direct translation (8.5 and 7.4 points) than the larger ones (5.7 to 6.5), which still finish ahead. NLLB gains most, from 22.2 to 34.9, and ends above zero-shot Qwen3.8-27B.

COMET-22 supports the advantage over retrieval for the 8B models and Qwen3.8-27B, but finds no difference for Llama-3.3-70B and a small loss for Gemma-4-31B (Appendix~\ref{app:inference}). The LLM judge likewise rates the 8B models more adequate after fine-tuning than with retrieval, but the three larger ones 0.2 to 0.3 points less adequate (Appendix~\ref{app:judge}). For these, much of the chrF++ gain may come from learning the translator's wording.

With 500 groups, all five LLMs come within 0.3 points of their scores with five random examples or exceed them, but stay below retrieval, which searches the entire pool for every input. Qwen3.8-27B passes retrieval with 1,000 groups (38.6 vs.\ 38.2), the 8B models and Llama-3.3-70B with 2,500, and Gemma-4-31B only with more. All curves still rise between 2,500 and 5,069 groups, so more translations would probably help. NLLB depends on fine-tuning, as five examples in its input halve the score (Appendix~\ref{app:setup}).

\begin{table}[t]
\centering\small
\setlength{\tabcolsep}{1.5pt}
\begin{tabular*}{\linewidth}{@{\extracolsep{\fill}}lrrrrrrr@{}}
\toprule
 & & \multicolumn{2}{c}{Few-shot} & \multicolumn{4}{c}{Fine-tuned on $n$ groups} \\
\cmidrule(lr){3-4}\cmidrule(lr){5-8}
\textbf{Model} & Direct & Rand. & Retr. & 500 & 1,000 & 2,500 & 5,069 \\
\midrule
Qwen3-8B & 28.9 & 30.2 & 34.4 & 30.6 & 33.1 & 35.9 & \textbf{37.4} \\
Llama-3.1-8B & 29.7 & 31.0 & 35.0 & 32.6 & 34.2 & 35.2 & \textbf{37.2} \\
NLLB-3.3B & 22.2 & 10.6 & 11.6 & 29.2 & 31.1 & 33.7 & \textbf{34.9} \\
\midrule
Qwen3.8-27B & 34.6 & 35.3 & 38.2 & 35.1 & 38.6 & 39.9 & \textbf{40.9} \\
Gemma-4-31B & 34.0 & 35.5 & 38.7 & 36.3 & 37.7 & 38.6 & \textbf{40.5} \\
Llama-3.3-70B & 33.0 & 33.9 & 37.2 & 34.8 & 36.8 & 38.0 & \textbf{38.7} \\
\bottomrule
\end{tabular*}
\caption{Test chrF++ for few-shot prompting with five random or retrieved examples and for fine-tuning on subsets of the pool. The last column averages three seeds, the other fine-tuning columns use one.}
\label{tab:ft}
\end{table}

Most of the gain transfers to a book the model has not seen (Table~\ref{tab:heldout} in Appendix~\ref{app:models}). Training on the other three books improves Qwen3-8B by 3.8 to 8.9 points on the held-out book, and adding the book's own chapters contributes a further 0.8 to 3.3. Removing a book changes both the amount and the composition of the training data, and all four books share a translator. The transfer may therefore reflect the translator's vocabulary and style as well as knowledge of Classical Chinese.

\begin{figure*}[t]
\centering
\definecolor{RQBlue}{HTML}{235D98}
\begin{tikzpicture}
\begin{axis}[name=a,width=0.46\linewidth,height=4.4cm,xtick={-3,-2,...,2},xmin=-3.25,xmax=2.05,ymin=0.45,ymax=4.55,
  ytick={1,2,3,4}, yticklabels={Verse, Technical, Narrative, Dialogue}, xlabel={$\Delta$ vs.\ argumentation},
  tick label style={font=\small}, label style={font=\small}, title={Text type}, title style={font=\small,yshift=-4pt},
  extra x ticks={0}, extra x tick labels={}, extra x tick style={grid=major, grid style={black!50}}]
\addplot[only marks, RQBlue, mark=*, mark size=1.7pt, error bars/.cd, x dir=both, x explicit]
  coordinates {(0.25,4) +- (0.43,0) (1.05,3) +- (0.40,0) (-2.21,2) +- (0.62,0) (0.60,1) +- (0.91,0)};
\end{axis}
\begin{axis}[at={(a.east)},anchor=west,xshift=2.9cm,width=0.43\linewidth,height=4.4cm,xtick={-1,0,...,2},xmin=-1.1,xmax=2.6,ymin=0.4,ymax=7.6,
  ytick={1,2,3,4,5,6,7}, yticklabels={Log length, Names, Rare chars., Quotation, Questions, Ellipsis, Parallelism}, xlabel={Change per standard deviation},
  tick label style={font=\small}, label style={font=\small}, title={Features}, title style={font=\small,yshift=-4pt},
  extra x ticks={0}, extra x tick labels={}, extra x tick style={grid=major, grid style={black!50}},]
\addplot[only marks, RQBlue, mark=*, mark size=1.7pt, error bars/.cd, x dir=both, x explicit]
  coordinates {(0.12,7) +- (0.10,0) (-0.55,6) +- (0.10,0) (0.07,5) +- (0.12,0) (-0.43,4) +- (0.11,0) (-0.42,3) +- (0.10,0) (0.98,2) +- (0.12,0) (2.13,1) +- (0.12,0)};
\end{axis}
\end{tikzpicture}

\vspace{4pt}
\includegraphics[width=\textwidth]{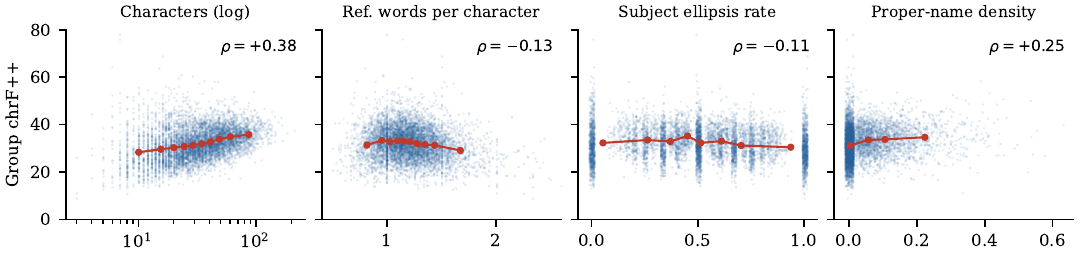}
\caption{Source style and translation quality for the 6,194 groups (three zero-shot models). \textbf{Top:} estimated differences in group-level chrF++ with 95\% confidence intervals. The left panel compares each type with argumentation, and the right shows associations with source features, holding other predictors fixed. \textbf{Bottom:} four features against group-level chrF++. Each point is a group, the line joins the means of ten equal-sized bins, and $\rho$ is Spearman's rank correlation. Appendix~\ref{app:surface} shows further features.}
\label{fig:style_effects}
\end{figure*}

\paragraph{\rqfour{} Source Style and Translation Quality}
A book's average score can reflect the kinds of passages it contains. In our corpus, 106 of 130 chapter units contain more than one predicted type. This variation lets us compare passages while controlling for the book and the translation system.

Technical writing has the lowest unadjusted mean (28.6 chrF++) and narrative the highest (34.9). After adjustment, technical passages score 2.2 points below argumentation ($p<0.01$), and narrative scores 1.1 points above it ($p<0.001$). Both patterns hold across the three models. The intervals for dialogue and verse include zero (Figure~\ref{fig:style_effects}).

The source features help explain why a book-level ranking can be misleading. A one-standard-deviation increase in log token count corresponds to 2.1 additional points. Once we account for length, type and other features, no book differs reliably from the \textit{Mengzi}. The short groups in the \textit{Xunzi} may partly explain its consistently low scores. The association with length may also reflect the behaviour of chrF++ on short passages.

Subject omission, described in Section~\ref{sec:intro}, points to a more specific difficulty. Groups with more predicates lacking an overt subject score lower ($-0.6$ points per standard deviation). Rare characters and quotation formulae also predict lower scores ($-0.4$ each). Proper-name density predicts higher scores ($+1.0$), possibly because names have stable equivalents. We find no reliable association for questions or, with chapter-clustered errors, parallelism. The ordinary least squares model explains 15\% of the variation in group scores.

\paragraph{Subject Recovery}
To see what happens in the output, we select the 3,242 groups (52\%) in which the source has at least one predicate without a subject and the reference supplies at least one subject pronoun. For each output we extract the subject pronouns (\textit{mi}, \textit{vi}, \textit{li}, \textit{ŝi}, \textit{ĝi}, \textit{ni}, \textit{ili}, \textit{oni}) and compare the set with that of the reference. The three systems choose exactly the translator's set in 26\% of the cases (22--28\% per system). Agreement is lowest in dialogue (19\%), where speakers alternate, and highest in narrative (33\%). Table~\ref{tab:pronouns} in Appendix~\ref{app:features} shows that the first person singular is recovered most often, while \textit{ni} `we' and \textit{ŝi} `she' are rarely recovered. The most frequent single substitution replaces the translator's \textit{li} `he' with the impersonal \textit{oni} `one', which avoids committing to a referent.

Outputs that agree with the translator's pronouns score 2.1 chrF++ points higher after controlling for length, book, system and text type ($p<0.001$). The difference remains 1.3 points when we delete all subject pronouns from both output and reference before scoring, so it does not come from the pronoun tokens alone. Appendices~\ref{app:surface} and~\ref{app:features} analyse further features.

\paragraph{Subject Restoration}
To test whether supplying subjects helps, we run three interventions with the five LLMs of the context experiment on all 876 test groups (Table~\ref{tab:subj}; per-model results in Appendix~\ref{app:context}). In self-restoration, the model first rewrites the source with the omitted subjects in brackets and then translates it. In GPT-OSS restoration, every model translates a source into which GPT-OSS-120B has inserted the subjects. As a diagnostic upper bound, the oracle prompt lists the subject pronouns of the reference. Neither restoration helps. Self-restoration lowers chrF++ for all five models (the 95\% chapter-bootstrap interval excludes zero for three), and both restorations lower COMET-22 and agreement with the translator's pronouns. The oracle hint raises agreement from 28\% to 43\% but changes chrF++ on these groups by only 0.2 points, so the association above more likely reflects passages whose subjects are easier to infer than the pronoun choice itself.

\begin{table}[t]
\centering\small
\setlength{\tabcolsep}{3pt}
\begin{tabular*}{\linewidth}{@{\extracolsep{\fill}}lrrrr@{}}
\toprule
\textbf{Type} & Groups & Direct & Retrieval & Fine-tuning \\
\midrule
Argumentation & 575 & 28.8 & +5.2 & +7.9 \\
Dialogue & 113 & 28.7 & +7.5 & \textbf{+12.5} \\
Narrative & 101 & 29.6 & +6.1 & +8.2 \\
Verse & 67 & 25.1 & +6.9 & +9.0 \\
Technical$^*$ & 20 & 26.2 & \textbf{+12.6} & +8.5 \\
\bottomrule
\end{tabular*}
\caption{Mean group-level chrF++ for direct translation and gains from retrieval and full-pool fine-tuning on the test set, averaged over Qwen3-8B and Llama-3.1-8B. Fine-tuning averages three seeds. $^*$All 20 technical groups come from two chapters.}
\label{tab:stylegains}
\end{table}

\begin{table}[t]
\centering\small
\setlength{\tabcolsep}{3pt}
\begin{tabular*}{\linewidth}{@{\extracolsep{\fill}}lrrrr@{}}
\toprule
\textbf{Condition} & chrF++ & chrF++$_S$ & COMET & Same$_S$ \\
\midrule
Zero-shot & 32.0 & 32.5 & 71.2 & 27.6 \\
Self-restoration & $-$0.6 & $-$0.7 & $-$1.8 & 22.8 \\
GPT-OSS restoration & 0.0 & $+$0.0 & $-$0.9 & 23.4 \\
Oracle pronouns & $+$0.1 & $+$0.2 & $+$0.0 & 42.9 \\
\bottomrule
\end{tabular*}
\caption{Subject restoration, mean of five LLMs: zero-shot scores and differences from them. $S$: the 549 test groups with an omitted subject and a reference subject pronoun. Same$_S$: \% of $S$ whose output has exactly the reference's subject pronouns.}
\label{tab:subj}
\end{table}

On the two 8B models, retrieval adds 7.5 points for dialogue and 5.2 for argumentation, from nearly equal direct scores (Table~\ref{tab:stylegains}).

The largest retrieval gain is for technical writing ($+12.6$), and it is the only type for which retrieval improves on fine-tuning. Repeated terminology may explain this, although only two chapters contribute technical passages.

Fine-tuning helps dialogue most. Its gain exceeds that of argumentation by 4.6 points in the interaction model (95\% interval 3.1 to 6.2), about twice the corresponding difference for retrieval (2.3, interval 0.8 to 3.9).

\section{Conclusion and Future Work}
\label{sec:conclusion}
We introduced \corpus{}, to our knowledge the first benchmark for machine translation from Classical Chinese into Esperanto, with 6,194 aligned sentence groups from four works of early Chinese philosophy. On held-out chapters, the best of 23 zero-shot systems, Gemini Pro, scored 37.3 chrF++. How existing translations are used matters greatly. Retrieving five similar translated passages with BM25 raised the five LLMs by 3.6 to 5.5 points, whereas pivots, random examples and context changed scores by about two points at most. Fine-tuning on the full pool beat retrieval on chrF++ for all five LLMs and reached 40.9, but the judge rated the three larger ones less adequate than with retrieval. To pass retrieval from the full pool, fine-tuning needed 1,000 to 5,069 groups, depending on the model.

Technical writing scored lowest. Where the source omits a subject, systems matched the translator's pronouns in only about a quarter of the groups, and restoring the subjects first did not help. Future work will add more technical chapters.

\section*{Limitations}
\corpus{} covers four works by one translator, with one reference per group. This keeps style and terminology consistent across the books, but the scores also reflect how closely an output follows this translator's wording, and a valid alternative may score lower. Likewise, our pronoun comparison measures agreement with the translator's choice of subject, and other choices can also be correct.

Our evaluation is automatic. chrF++ and COMET-22 agree closely across systems ($r=0.97$), although COMET-22 was not trained on human judgements for Classical Chinese or Esperanto. Human ratings would show how well these metrics and the LLM judge reflect translation quality for this pair, and how useful the outputs are to translators.

The alignment was done by hand and proofread, without a separate measure of inter-annotator agreement. The text-type labels follow written definitions but come from an LLM and were not checked by hand, and the parser was validated on the \textit{Mengzi} only. The style analysis controls for book and chapter, and its results are best read as associations.

NLLB translates sentence by sentence with a Modern Chinese language code, whereas the LLMs translate whole groups, so comparisons between the two architectures are approximate. Full-pool fine-tuning uses three seeds, and the learning curves and held-out-book runs use one. The held-out books share the translator of the training data, and transfer to other translators remains to be tested.

\section*{Ethics Statement}
Only public-domain Classical Chinese text was sent to hosted models, for style annotation and for the DeepSeek, Gemini and Google Translate runs. Apart from the few passages quoted in this paper, the Esperanto translations were processed only locally, as was all scoring. The aligned corpus is available from the authors on request. We do not release fine-tuned weights.
AI tools assisted with manuscript editing, illustrative examples, figures, literature searches and analysis code.

\section*{Acknowledgements}
We are grateful to the late Professor Teruhiro Sasaki, whose Esperanto translations made this work possible, to Sun Mingxiao (Semio), who edited the four books and gave permission to use the translations, and to the \textit{Internacia Esperanto-Muzeo en Zaozhuang-a Universitato} (International Esperanto Museum at Zaozhuang University).

\bibliography{custom}

@inproceedings{wang-etal-2023-evahan,
  author = {Wang, Dongbo and
      Lin, Litao and
      Zhao, Zhixiao and
      Ye, Wenhao and
      Meng, Kai and
      Sun, Wenlong and
      Zhao, Lianzhen and
      Zhao, Xue and
      Shen, Si and
      Zhang, Wei and
      Li, Bin},
  title = {{E}va{H}an2023: Overview of the First International {A}ncient {C}hinese Translation Bakeoff},
  booktitle = {Proceedings of {ALT}2023: Ancient Language Translation Workshop},
  month = {September},
  year = {2023},
  address = {Macau SAR, China},
  publisher = {Asia-Pacific Association for Machine Translation},
  pages = {1--14},
  url = {https://aclanthology.org/2023.alt-1.1/}
}

@inproceedings{alt2023-llm-a2m,
  author = {Cao, Jiahuan and Peng, Dezhi and Shi, Yongxin and Jiang, Zongyuan and Jin, Lianwen},
  title = {Translating {A}ncient {C}hinese to {M}odern {C}hinese at Scale: A Large Language Model-based Approach},
  booktitle = {Proceedings of {ALT}2023: Ancient Language Translation Workshop},
  month = {September},
  year = {2023},
  address = {Macau SAR, China},
  publisher = {Asia-Pacific Association for Machine Translation},
  pages = {61--69},
  url = {https://aclanthology.org/2023.alt-1.9/}
}

@inproceedings{chen2025poetmt,
  author = {Chen, Andong and
      Lou, Lianzhang and
      Chen, Kehai and
      Bai, Xuefeng and
      Xiang, Yang and
      Yang, Muyun and
      Zhao, Tiejun and
      Zhang, Min},
  title = {Benchmarking {LLM}s for Translating {Classical Chinese} Poetry: Evaluating Adequacy, Fluency, and Elegance},
  booktitle = {Proceedings of the 2025 Conference on Empirical Methods in Natural Language Processing},
  month = {November},
  year = {2025},
  address = {Suzhou, China},
  publisher = {Association for Computational Linguistics},
  pages = {33019--33036},
  doi = {10.18653/v1/2025.emnlp-main.1678},
  isbn = {979-8-89176-332-6},
  url = {https://aclanthology.org/2025.emnlp-main.1678/}
}

@inproceedings{alp2025-metrics,
  author = {Bennett, Eric R. and Han, HyoJung and Yang, Xinchen and Schonebaum, Andrew and Carpuat, Marine},
  title = {Evaluating Evaluation Metrics for {A}ncient {C}hinese to {E}nglish Machine Translation},
  booktitle = {Proceedings of the Second Workshop on Ancient Language Processing},
  month = {May},
  year = {2025},
  address = {The Albuquerque Convention Center, Laguna},
  publisher = {Association for Computational Linguistics},
  pages = {71--76},
  doi = {10.18653/v1/2025.alp-1.9},
  isbn = {979-8-89176-235-0},
  url = {https://aclanthology.org/2025.alp-1.9/}
}

@inproceedings{thai2022exploring,
  author = {Thai, Katherine and
      Karpinska, Marzena and
      Krishna, Kalpesh and
      Ray, William and
      Inghilleri, Moira and
      Wieting, John and
      Iyyer, Mohit},
  title = {Exploring Document-Level Literary Machine Translation with Parallel Paragraphs from World Literature},
  booktitle = {Proceedings of the 2022 Conference on Empirical Methods in Natural Language Processing},
  month = {December},
  year = {2022},
  address = {Abu Dhabi, United Arab Emirates},
  publisher = {Association for Computational Linguistics},
  pages = {9882--9902},
  doi = {10.18653/v1/2022.emnlp-main.672},
  url = {https://aclanthology.org/2022.emnlp-main.672/}
}

@inproceedings{karpinska2023large,
  author = {Karpinska, Marzena and Iyyer, Mohit},
  title = {Large Language Models Effectively Leverage Document-level Context for Literary Translation, but Critical Errors Persist},
  booktitle = {Proceedings of the Eighth Conference on Machine Translation},
  month = {December},
  year = {2023},
  address = {Singapore},
  publisher = {Association for Computational Linguistics},
  pages = {419--451},
  doi = {10.18653/v1/2023.wmt-1.41},
  url = {https://aclanthology.org/2023.wmt-1.41/}
}

@inproceedings{difficulty,
  author = {Proietti, Lorenzo and Perrella, Stefano and Zouhar, Vil{\'e}m and Navigli, Roberto and Kocmi, Tom},
  title = {Estimating Machine Translation Difficulty},
  booktitle = {Findings of the {A}ssociation for {C}omputational {L}inguistics: {EMNLP} 2025},
  month = {November},
  year = {2025},
  address = {Suzhou, China},
  publisher = {Association for Computational Linguistics},
  pages = {24261--24285},
  doi = {10.18653/v1/2025.findings-emnlp.1317},
  isbn = {979-8-89176-335-7},
  url = {https://aclanthology.org/2025.findings-emnlp.1317/}
}

@inproceedings{genres,
  author = {van der Wees, Marlies and Bisazza, Arianna and Monz, Christof},
  title = {Evaluation of Machine Translation Performance Across Multiple Genres and Languages},
  booktitle = {Proceedings of the Eleventh International Conference on Language Resources and Evaluation ({LREC} 2018)},
  month = {May},
  year = {2018},
  address = {Miyazaki, Japan},
  publisher = {European Language Resources Association (ELRA)},
  pages = {3822--3827},
  url = {https://aclanthology.org/L18-1604/}
}

@inproceedings{popovic-2015-chrf,
  author = {Popovi{\'c}, Maja},
  title = {chr{F}: character n-gram {F}-score for automatic {MT} evaluation},
  booktitle = {Proceedings of the Tenth Workshop on Statistical Machine Translation},
  month = {September},
  year = {2015},
  address = {Lisbon, Portugal},
  publisher = {Association for Computational Linguistics},
  pages = {392--395},
  doi = {10.18653/v1/W15-3049},
  url = {https://aclanthology.org/W15-3049/}
}

@inproceedings{chrfplus,
  author = {Popovi{\'c}, Maja},
  title = {chr{F}++: words helping character n-grams},
  booktitle = {Proceedings of the Second Conference on Machine Translation},
  month = {September},
  year = {2017},
  address = {Copenhagen, Denmark},
  publisher = {Association for Computational Linguistics},
  pages = {612--618},
  doi = {10.18653/v1/W17-4770},
  url = {https://aclanthology.org/W17-4770/}
}

@inproceedings{papineni-etal-2002-bleu,
  author = {Papineni, Kishore and Roukos, Salim and Ward, Todd and Zhu, Wei-Jing},
  title = {{BLEU}: A Method for Automatic Evaluation of Machine Translation},
  booktitle = {Proceedings of the 40th Annual Meeting of the {A}ssociation for {C}omputational {L}inguistics},
  month = {July},
  year = {2002},
  address = {Philadelphia, Pennsylvania, USA},
  publisher = {Association for Computational Linguistics},
  pages = {311--318},
  doi = {10.3115/1073083.1073135},
  url = {https://aclanthology.org/P02-1040/}
}

@inproceedings{post-2018-call,
  author = {Post, Matt},
  title = {A Call for Clarity in Reporting {BLEU} Scores},
  booktitle = {Proceedings of the Third Conference on Machine Translation: Research Papers},
  month = {October},
  year = {2018},
  address = {Brussels, Belgium},
  publisher = {Association for Computational Linguistics},
  pages = {186--191},
  doi = {10.18653/v1/W18-6319},
  url = {https://aclanthology.org/W18-6319/}
}

@inproceedings{koehn-2004-statistical,
  author = {Koehn, Philipp},
  title = {Statistical Significance Tests for Machine Translation Evaluation},
  booktitle = {Proceedings of the 2004 Conference on Empirical Methods in Natural Language Processing},
  month = {July},
  year = {2004},
  address = {Barcelona, Spain},
  publisher = {Association for Computational Linguistics},
  pages = {388--395},
  url = {https://aclanthology.org/W04-3250/}
}

@inproceedings{esperanto-mt-2026,
  author = {de Gibert, Ona and de Gibert, Llu{\'i}s},
  title = {Open Machine Translation for {E}speranto},
  booktitle = {Proceedings of the {SIGUL} 2026 Joint Workshop with {ELE}, {EURALI}, and {DCLRL}: Towards Inclusivity and Equality: Language Resources and Technologies for Under-Resourced and Endangered Languages},
  month = {May},
  year = {2026},
  address = {Palma, Mallorca, Spain},
  publisher = {ELRA Language Resources Association (ELRA)},
  pages = {312--329},
  doi = {10.63317/3n9oi9k3867m},
  url = {https://aclanthology.org/2026.sigul-1.31/}
}

@inproceedings{pivot-related-2026,
  author = {Ramasethu, Aishwarya and Garg, Rohin and Allu, Niyathi and Fartale, Harshwardhan and Chan, Dun Li},
  title = {Can Linguistically Related Languages Guide {LLM} Translation in Low-Resource Settings?},
  booktitle = {Proceedings for the Ninth Workshop on Technologies for Machine Translation of Low Resource Languages ({L}o{R}es{MT} 2026)},
  month = {March},
  year = {2026},
  address = {Rabat, Morocco},
  publisher = {Association for Computational Linguistics},
  pages = {168--185},
  doi = {10.18653/v1/2026.loresmt-1.14},
  isbn = {979-8-89176-366-1},
  url = {https://aclanthology.org/2026.loresmt-1.14/}
}

@inproceedings{hu2022lora,
  author = {Hu, Edward J. and
      Shen, Yelong and
      Wallis, Phillip and
      Allen-Zhu, Zeyuan and
      Li, Yuanzhi and
      Wang, Shean and
      Wang, Lu and
      Chen, Weizhu},
  title = {{LoRA: Low-Rank Adaptation of Large Language Models}},
  booktitle = {International Conference on Learning Representations},
  year = {2022},
  url = {https://iclr.cc/virtual/2022/poster/6319}
}

@inproceedings{tanzer2024mtob,
  author = {Tanzer, Garrett and Suzgun, Mirac and Visser, Eline and Jurafsky, Dan and Melas-Kyriazi, Luke},
  title = {{A Benchmark for Learning to Translate a New Language from One Grammar Book}},
  booktitle = {International Conference on Learning Representations},
  year = {2024},
  pages = {18955--18985},
  url = {https://proceedings.iclr.cc/paper_files/paper/2024/hash/52d63f9e4b81f866bf69fb3c834aad47-Abstract-Conference.html}
}

@inproceedings{aycock2024grammar,
  author = {Aycock, Seth and Stap, David and Wu, Di and Monz, Christof and Sima'an, Khalil},
  title = {{Can LLMs Really Learn to Translate a Low-Resource Language from One Grammar Book?}},
  booktitle = {International Conference on Learning Representations},
  year = {2025},
  pages = {12334--12357},
  url = {https://proceedings.iclr.cc/paper_files/paper/2025/hash/20f44da80080d76bbc35bca0027f14e6-Abstract-Conference.html}
}

@inproceedings{guo2023erya,
  author = {Guo, Geyang and Yang, Jiarong and Lu, Fengyuan and Qin, Jiaxin and Tang, Tianyi and Zhao, Wayne Xin},
  title = {{Towards Effective Ancient Chinese Translation: Dataset, Model, and Evaluation}},
  editor = {Liu, Fei and Duan, Nan and Xu, Qingting and Hong, Yu},
  booktitle = {Natural Language Processing and Chinese Computing: 12th National {CCF} Conference, {NLPCC} 2023, Proceedings, Part {II}},
  year = {2023},
  address = {Cham},
  publisher = {Springer Nature Switzerland},
  pages = {416--427},
  doi = {10.1007/978-3-031-44696-2_33},
  url = {https://link.springer.com/chapter/10.1007/978-3-031-44696-2_33}
}

@inproceedings{kudugunta2023madlad,
  author = {Kudugunta, Sneha and
      Caswell, Isaac and
      Zhang, Biao and
      Garcia, Xavier and
      Xin, Derrick and
      Kusupati, Aditya and
      Stella, Romi and
      Bapna, Ankur and
      Firat, Orhan},
  title = {{MADLAD-400: A Multilingual And Document-Level Large Audited Dataset}},
  editor = {A. Oh and T. Naumann and A. Globerson and K. Saenko and M. Hardt and S. Levine},
  booktitle = {Advances in Neural Information Processing Systems},
  volume = {36},
  year = {2023},
  publisher = {Curran Associates, Inc.},
  pages = {67284--67296},
  doi = {10.52202/075280-2940},
  url = {https://proceedings.neurips.cc/paper_files/paper/2023/hash/d49042a5d49818711c401d34172f9900-Abstract-Datasets_and_Benchmarks.html}
}

@article{nllb2022,
  author = {{NLLB Team}},
  title = {Scaling neural machine translation to 200 languages},
  journal = {Nature},
  volume = {630},
  number = {8018},
  year = {2024},
  pages = {841--846},
  doi = {10.1038/s41586-024-07335-x},
  url = {https://www.nature.com/articles/s41586-024-07335-x}
}

@misc{yang2025qwen3,
  author = {Yang, An and
      Li, Anfeng and
      Yang, Baosong and
      Zhang, Beichen and
      Hui, Binyuan and
      Zheng, Bo and
      Yu, Bowen and
      Gao, Chang and
      Huang, Chengen and
      Lv, Chenxu and
      Zheng, Chujie and
      Liu, Dayiheng and
      Zhou, Fan and
      Huang, Fei and
      Hu, Feng and
      Ge, Hao and
      Wei, Haoran and
      Lin, Huan and
      Tang, Jialong and
      Yang, Jian and
      Tu, Jianhong and
      Zhang, Jianwei and
      Yang, Jianxin and
      Yang, Jiaxi and
      Zhou, Jing and
      Zhou, Jingren and
      Lin, Junyang and
      Dang, Kai and
      Bao, Keqin and
      Yang, Kexin and
      Yu, Le and
      Deng, Lianghao and
      Li, Mei and
      Xue, Mingfeng and
      Li, Mingze and
      Zhang, Pei and
      Wang, Peng and
      Zhu, Qin and
      Men, Rui and
      Gao, Ruize and
      Liu, Shixuan and
      Luo, Shuang and
      Li, Tianhao and
      Tang, Tianyi and
      Yin, Wenbiao and
      Ren, Xingzhang and
      Wang, Xinyu and
      Zhang, Xinyu and
      Ren, Xuancheng and
      Fan, Yang and
      Su, Yang and
      Zhang, Yichang and
      Zhang, Yinger and
      Wan, Yu and
      Liu, Yuqiong and
      Wang, Zekun and
      Cui, Zeyu and
      Zhang, Zhenru and
      Zhou, Zhipeng and
      Qiu, Zihan},
  title = {{Qwen3 Technical Report}},
  year = {2025},
  eprint = {2505.09388},
  archivePrefix = {arXiv},
  url = {https://arxiv.org/abs/2505.09388}
}

@misc{gemmatwo,
  author = {{Gemma Team}},
  title = {{Gemma 2: Improving Open Language Models at a Practical Size}},
  year = {2024},
  eprint = {2408.00118},
  archivePrefix = {arXiv},
  url = {https://arxiv.org/abs/2408.00118}
}

@misc{gemmafour,
  author = {{Gemma Team}},
  title = {{Gemma 4 Technical Report}},
  year = {2026},
  eprint = {2607.02770},
  archivePrefix = {arXiv},
  url = {https://arxiv.org/abs/2607.02770}
}

@misc{glmfour,
  author = {{GLM Team}},
  title = {{ChatGLM: A Family of Large Language Models from GLM-130B to GLM-4 All Tools}},
  year = {2024},
  eprint = {2406.12793},
  archivePrefix = {arXiv},
  url = {https://arxiv.org/abs/2406.12793}
}

@misc{aya,
  author = {Aryabumi, Viraat and
      Dang, John and
      Talupuru, Dwarak and
      Dash, Saurabh and
      Cairuz, David and
      Lin, Hangyu and
      Venkitesh, Bharat and
      Smith, Madeline and
      Campos, Jon Ander and
      Tan, Yi Chern and
      Marchisio, Kelly and
      Bartolo, Max and
      Ruder, Sebastian and
      Locatelli, Acyr and
      Kreutzer, Julia and
      Frosst, Nick and
      Gomez, Aidan and
      Blunsom, Phil and
      Fadaee, Marzieh and
      Üstün, Ahmet and
      Hooker, Sara},
  title = {{Aya 23: Open Weight Releases to Further Multilingual Progress}},
  year = {2024},
  eprint = {2405.15032},
  archivePrefix = {arXiv},
  url = {https://arxiv.org/abs/2405.15032}
}

@misc{gptoss,
  author = {{OpenAI}},
  title = {{gpt-oss-120b \& gpt-oss-20b Model Card}},
  year = {2025},
  eprint = {2508.10925},
  archivePrefix = {arXiv},
  url = {https://arxiv.org/abs/2508.10925}
}

@article{bates2015lme4,
  author = {Bates, Douglas and Mächler, Martin and Bolker, Ben and Walker, Steve},
  title = {Fitting Linear Mixed-Effects Models Using {lme4}},
  journal = {Journal of Statistical Software},
  volume = {67},
  number = {1},
  year = {2015},
  pages = {1--48},
  doi = {10.18637/jss.v067.i01},
  url = {https://www.jstatsoft.org/article/view/v067i01}
}

@inproceedings{yasuoka2019ud,
  author = {Yasuoka, Koichi},
  title = {{Universal Dependencies} Treebank of the {Four Books} in {Classical Chinese}},
  booktitle = {10th International Conference of Digital Archives and Digital Humanities ({DADH} 2019)},
  month = {December},
  year = {2019},
  publisher = {Digital Archives and Digital Humanities},
  pages = {20--28},
  url = {https://hdl.handle.net/2433/245217}
}

@misc{suparkanbun,
  author = {Yasuoka, Koichi},
  title = {{SuPar-Kanbun}: Tokenizer, {POS}-tagger and dependency-parser for {Classical Chinese}},
  year = {2021},
  note = {Software, first released in 2021},
  url = {https://github.com/KoichiYasuoka/SuPar-Kanbun}
}

@misc{llama31,
  author = {{Meta}},
  title = {{Llama 3.1} model card},
  year = {2024},
  url = {https://huggingface.co/meta-llama/Llama-3.1-8B-Instruct}
}

@misc{llama33,
  author = {{Meta}},
  title = {{Llama 3.3} model card},
  year = {2024},
  url = {https://huggingface.co/meta-llama/Llama-3.3-70B-Instruct}
}

@misc{qwen38,
  author = {{Qwen Team}},
  title = {{Qwen3.8-27B} model card},
  year = {2026},
  url = {https://huggingface.co/Qwen/Qwen3.8-27B}
}

@misc{xunzi,
  author = {{Xunzillm4cc}},
  title = {{Xunzi-Qwen1.5-7B} model card},
  year = {2024},
  url = {https://modelscope.cn/models/Xunzillm4cc/Xunzi-Qwen1.5-7B}
}

@incollection{greatrex2018virgil,
  author = {Greatrex, Geoffrey},
  title = {Translations of {Virgil} into {Esperanto}},
  editor = {Braund, Susanna and Torlone, Zara Martirosova},
  booktitle = {Virgil and his Translators},
  year = {2018},
  publisher = {Oxford University Press},
  pages = {124--135},
  doi = {10.1093/oso/9780198810810.003.0009},
  url = {https://doi.org/10.1093/oso/9780198810810.003.0009}
}

@incollection{hansen2025translation,
  author = {Hansen, Chad and Wong, David and Rosemont, Jr., Henry},
  title = {Translating and Interpreting {Chinese} Philosophy},
  editor = {Zalta, Edward N. and Nodelman, Uri},
  booktitle = {The {Stanford} Encyclopedia of Philosophy},
  edition = {Winter 2025},
  year = {2025},
  publisher = {Metaphysics Research Lab, Stanford University},
  url = {https://plato.stanford.edu/archives/win2025/entries/chinese-translate-interpret/}
}

@inproceedings{bick2020esperanto,
  author = {Bick, Eckhard},
  title = {Syntax and Semantics in a Treebank for {Esperanto}},
  booktitle = {Proceedings of the Twelfth Language Resources and Evaluation Conference},
  month = {May},
  year = {2020},
  address = {Marseille, France},
  publisher = {European Language Resources Association},
  pages = {5120--5127},
  url = {https://aclanthology.org/2020.lrec-1.630/}
}

@inproceedings{poncelas2020literary,
  author = {Poncelas, Alberto and Buts, Jan and Hadley, James and Way, Andy},
  title = {Using Multiple Subwords to Improve {English}-{Esperanto} Automated Literary Translation Quality},
  booktitle = {Proceedings of the 3rd Workshop on Technologies for {MT} of Low Resource Languages},
  month = {December},
  year = {2020},
  address = {Suzhou, China},
  publisher = {Association for Computational Linguistics},
  pages = {108--117},
  doi = {10.18653/v1/2020.loresmt-1.14},
  url = {https://aclanthology.org/2020.loresmt-1.14/}
}

@inproceedings{agrawal2023selection,
  author = {Agrawal, Sweta and Zhou, Chunting and Lewis, Mike and Zettlemoyer, Luke and Ghazvininejad, Marjan},
  title = {In-context Examples Selection for Machine Translation},
  booktitle = {Findings of the {A}ssociation for {C}omputational {L}inguistics: {ACL} 2023},
  month = {July},
  year = {2023},
  address = {Toronto, Canada},
  publisher = {Association for Computational Linguistics},
  pages = {8857--8873},
  doi = {10.18653/v1/2023.findings-acl.564},
  url = {https://aclanthology.org/2023.findings-acl.564/}
}

@book{zamenhof1887,
  author = {Zamenhof, L. L.},
  title = {Mezhdunarodnyi yazyk: Predislovie i polnyi uchebnik [{International} Language: Foreword and Complete Textbook]},
  year = {1887},
  address = {Warsaw},
  publisher = {Ch. Kelter},
  note = {In Russian, published under the pseudonym Dr. Esperanto},
  url = {https://commons.wikimedia.org/wiki/File:Unua_Libro_ru_1st_ed.pdf}
}

@inproceedings{lin-etal-2025-large,
  author = {Lin, Dianqing and Aruukhan and Hou, Hongxu and Sun, Shuo and Chen, Wei and Yang, Yichen and Shi, Guodong},
  title = {Can Large Language Models Translate Unseen Languages in Underrepresented Scripts?},
  booktitle = {Proceedings of the 2025 Conference on Empirical Methods in Natural Language Processing},
  month = {November},
  year = {2025},
  address = {Suzhou, China},
  publisher = {Association for Computational Linguistics},
  pages = {23137--23150},
  doi = {10.18653/v1/2025.emnlp-main.1179},
  url = {https://aclanthology.org/2025.emnlp-main.1179/}
}

@inproceedings{compaore-etal-2026-neural,
  author = {Compaor{\'e}, Walker Stanislas R. and
      Ouattara, Maimouna and
      Kafando, Rodrique and
      Kabor{\'e}, Abdoul Kader and
      Saban{\'e}, Aminata and
      Bissyand{\'e}, Tegawend{\'e} F.},
  title = {Neural Machine Translation for {F}rench{--}{M}oor{\'e}: Adapting Large Language Models to Low-Resource Languages},
  booktitle = {Proceedings of the Second Workshop on Language Models for Low-Resource Languages ({L}o{R}es{LM} 2026)},
  month = {March},
  year = {2026},
  address = {Rabat, Morocco},
  publisher = {Association for Computational Linguistics},
  pages = {615--622},
  doi = {10.18653/v1/2026.loreslm-1.53},
  url = {https://aclanthology.org/2026.loreslm-1.53/}
}

@inproceedings{robinson-etal-2023-chatgpt,
  author = {Robinson, Nathaniel R. and Ogayo, Perez and Mortensen, David R. and Neubig, Graham},
  title = {{C}hat{GPT} {MT}: Competitive for High- (but Not Low-) Resource Languages},
  booktitle = {Proceedings of the Eighth Conference on Machine Translation},
  month = {December},
  year = {2023},
  address = {Singapore},
  publisher = {Association for Computational Linguistics},
  pages = {392--418},
  doi = {10.18653/v1/2023.wmt-1.40},
  url = {https://aclanthology.org/2023.wmt-1.40/}
}

@inproceedings{zhu-etal-2024-multilingual,
  author = {Zhu, Wenhao and
      Liu, Hongyi and
      Dong, Qingxiu and
      Xu, Jingjing and
      Huang, Shujian and
      Kong, Lingpeng and
      Chen, Jiajun and
      Li, Lei},
  title = {Multilingual Machine Translation with Large Language Models: Empirical Results and Analysis},
  booktitle = {Findings of the {A}ssociation for {C}omputational {L}inguistics: {NAACL} 2024},
  month = {June},
  year = {2024},
  address = {Mexico City, Mexico},
  publisher = {Association for Computational Linguistics},
  pages = {2765--2781},
  doi = {10.18653/v1/2024.findings-naacl.176},
  url = {https://aclanthology.org/2024.findings-naacl.176/}
}

@inproceedings{zhang-etal-2024-teaching,
  author = {Zhang, Chen and Liu, Xiao and Lin, Jiuheng and Feng, Yansong},
  title = {Teaching Large Language Models an Unseen Language on the Fly},
  booktitle = {Findings of the {A}ssociation for {C}omputational {L}inguistics: {ACL} 2024},
  month = {August},
  year = {2024},
  address = {Bangkok, Thailand},
  publisher = {Association for Computational Linguistics},
  pages = {8783--8800},
  doi = {10.18653/v1/2024.findings-acl.519},
  url = {https://aclanthology.org/2024.findings-acl.519/}
}

@inproceedings{zhang-etal-2024-hire,
  author = {Zhang, Kexun and Choi, Yee Man and Song, Zhenqiao and He, Taiqi and Wang, William Yang and Li, Lei},
  title = {Hire a Linguist!: Learning Endangered Languages in {LLM}s with In-Context Linguistic Descriptions},
  booktitle = {Findings of the {A}ssociation for {C}omputational {L}inguistics: {ACL} 2024},
  month = {August},
  year = {2024},
  address = {Bangkok, Thailand},
  publisher = {Association for Computational Linguistics},
  pages = {15654--15669},
  doi = {10.18653/v1/2024.findings-acl.925},
  url = {https://aclanthology.org/2024.findings-acl.925/}
}

@inproceedings{pei-etal-2025-understanding,
  author = {Pei, Renhao and Liu, Yihong and Lin, Peiqin and Yvon, Fran{\c{c}}ois and Sch{\"u}tze, Hinrich},
  title = {Understanding In-Context Machine Translation for Low-Resource Languages: A Case Study on {M}anchu},
  booktitle = {Proceedings of the 63rd Annual Meeting of the {A}ssociation for {C}omputational {L}inguistics (Volume 1: Long Papers)},
  month = {July},
  year = {2025},
  address = {Vienna, Austria},
  publisher = {Association for Computational Linguistics},
  pages = {8767--8788},
  doi = {10.18653/v1/2025.acl-long.429},
  url = {https://aclanthology.org/2025.acl-long.429/}
}

@inproceedings{merx-etal-2024-low,
  author = {Merx, Rapha{\"e}l and Mahmudi, Aso and Langford, Katrina and de Araujo, Leo Alberto and Vylomova, Ekaterina},
  title = {Low-Resource Machine Translation through Retrieval-Augmented {LLM} Prompting: A Study on the {M}ambai Language},
  booktitle = {Proceedings of the 2nd Workshop on Resources and Technologies for Indigenous, Endangered and Lesser-resourced Languages in Eurasia ({EURALI}) @ {LREC}-{COLING} 2024},
  month = {May},
  year = {2024},
  address = {Torino, Italia},
  publisher = {ELRA and ICCL},
  pages = {1--11},
  url = {https://aclanthology.org/2024.eurali-1.1/}
}

@inproceedings{rei-etal-2022-comet,
  author = {Rei, Ricardo and
      de Souza, Jos{\'e} G. C. and
      Alves, Duarte M. and
      Zerva, Chrysoula and
      Farinha, Ana C and
      Glushkova, Taisiya and
      Lavie, Alon and
      Coheur, Luisa and
      Martins, Andr{\'e} F. T.},
  title = {{COMET}-22: {Unbabel}-{IST} 2022 Submission for the Metrics Shared Task},
  booktitle = {Proceedings of the Seventh Conference on Machine Translation ({WMT})},
  month = {December},
  year = {2022},
  address = {Abu Dhabi, United Arab Emirates (Hybrid)},
  publisher = {Association for Computational Linguistics},
  pages = {578--585},
  doi = {10.18653/v1/2022.wmt-1.52},
  url = {https://aclanthology.org/2022.wmt-1.52/}
}

@inproceedings{imperial-etal-2026-complexitymt,
  author = {Imperial, Joseph Marvin and
      Liang, Junhong and
      Shoer, Belal and
      Barayan, Abdullah and
      Wilkens, Rodrigo and
      Mussa, Omar and
      Knight, Dawn and
      Ribeiro, Eug{\'e}nio and
      Kochmar, Ekaterina and
      Vajjala, Sowmya and
      Alva-Manchego, Fernando and
      Tayyar Madabushi, Harish},
  title = {{ComplexityMT}: Benchmarking the Interaction Between Text Complexity and Machine Translation},
  editor = {Lee, Hung-Yi and Dev, Sunipa and Li, Jessy and Elliott, Desmond},
  booktitle = {Findings of the {A}ssociation for {C}omputational {L}inguistics: {EMNLP} 2026},
  month = {October},
  year = {2026},
  address = {Budapest, Hungary},
  publisher = {Association for Computational Linguistics},
  pages = {9269--9283},
  doi = {10.18653/2026.findings-emnlp.442},
  url = {https://aclanthology.org/2026.findings-emnlp.442/}
}

@misc{zheng2026hymt3,
  author = {Zheng, Mao and
      Li, Zheng and
      Liu, Fangxu and
      Chen, Tao and
      Qu, Bingxin and
      Lv, Bo and
      Sun, Mingrui and
      Li, Hongyu and
      Huang, Hong and
      Song, Jinlong and
      Wu, Decheng and
      Yu, Guanghua},
  title = {{Hy-MT3}: More Accurate, Robust and Practical Multilingual Translation Models in the Wild},
  year = {2026},
  eprint = {2611.27673},
  archivePrefix = {arXiv},
  primaryClass = {cs.CL},
  url = {https://arxiv.org/abs/2611.27673}
}

@misc{indextranslate2026,
  author = {Li, Tianjiao and
      Yu, Mengran and
      Shi, Chenyu and
      Zhang, Lusheng and
      Chen, Qisi and
      Zhou, Yanshan and
      Qi, Ji and
      Liu, Jingying and
      Feng, Yuang and
      Cui, Ziang and
      Yan, Tianxing},
  title = {{Index-Translate}: A Multilingual Translation Model Family --- Text, Speech, Controlled Dubbing, and Long-Document Translation},
  year = {2026},
  eprint = {2609.40181},
  archivePrefix = {arXiv},
  url = {https://arxiv.org/abs/2609.40181}
}

@misc{qwen4,
  author = {{Qwen Team}},
  title = {{Qwen4-35B-A3B}},
  month = {December},
  year = {2026},
  url = {https://huggingface.co/Qwen/Qwen4-35B-A3B}
}

@misc{deepseekv4,
  author = {{DeepSeek-AI}},
  title = {{DeepSeek-V4}: Towards Highly Efficient Million-Token Context Intelligence},
  year = {2026},
  eprint = {2606.19348},
  archivePrefix = {arXiv},
  url = {https://arxiv.org/abs/2606.19348}
}

@misc{gemini38flash,
  author = {{Google DeepMind}},
  title = {{Gemini 3.8 Flash} model card},
  year = {2026},
  url = {https://deepmind.google/models/model-cards/gemini-3-8-flash/}
}

@misc{geminiteam2023,
  author = {{Gemini Team}},
  title = {{Gemini}: A Family of Highly Capable Multimodal Models},
  year = {2023},
  eprint = {2312.11805},
  archivePrefix = {arXiv},
  url = {https://arxiv.org/abs/2312.11805}
}

@inproceedings{kwon2023vllm,
  author = {Kwon, Woosuk and
      Li, Zhuohan and
      Zhuang, Siyuan and
      Sheng, Ying and
      Zheng, Lianmin and
      Yu, Cody Hao and
      Gonzalez, Joseph E. and
      Zhang, Hao and
      Stoica, Ion},
  title = {Efficient Memory Management for Large Language Model Serving with {PagedAttention}},
  booktitle = {Proceedings of the 29th Symposium on Operating Systems Principles},
  year = {2023},
  publisher = {Association for Computing Machinery},
  pages = {611--626},
  doi = {10.1145/3600006.3613165},
  url = {https://doi.org/10.1145/3600006.3613165}
}

@article{robertson2009bm25,
  author = {Robertson, Stephen and Zaragoza, Hugo},
  title = {The Probabilistic Relevance Framework: {BM25} and Beyond},
  journal = {Foundations and Trends in Information Retrieval},
  volume = {3},
  number = {4},
  year = {2009},
  pages = {333--389},
  doi = {10.1561/1500000019},
  url = {https://doi.org/10.1561/1500000019}
}

@inproceedings{wolf-etal-2020-transformers,
  author = {Wolf, Thomas and
      Debut, Lysandre and
      Sanh, Victor and
      Chaumond, Julien and
      Delangue, Clement and
      Moi, Anthony and
      Cistac, Pierric and
      Rault, Tim and
      Louf, R{\'e}mi and
      Funtowicz, Morgan and
      Davison, Joe and
      Shleifer, Sam and
      von Platen, Patrick and
      Ma, Clara and
      Jernite, Yacine and
      Plu, Julien and
      Xu, Canwen and
      Le Scao, Teven and
      Gugger, Sylvain and
      Drame, Mariama and
      Lhoest, Quentin and
      Rush, Alexander},
  title = {Transformers: State-of-the-Art Natural Language Processing},
  booktitle = {Proceedings of the 2020 Conference on Empirical Methods in Natural Language Processing: System Demonstrations},
  month = {October},
  year = {2020},
  address = {Online},
  publisher = {Association for Computational Linguistics},
  pages = {38--45},
  doi = {10.18653/v1/2020.emnlp-demos.6},
  url = {https://aclanthology.org/2020.emnlp-demos.6/}
}

@misc{qwen3embedding,
  author = {Zhang, Yanzhao and
      Li, Mingxin and
      Long, Dingkun and
      Zhang, Xin and
      Lin, Huan and
      Yang, Baosong and
      Xie, Pengjun and
      Yang, An and
      Liu, Dayiheng and
      Lin, Junyang and
      Huang, Fei and
      Zhou, Jingren},
  title = {{Qwen3 Embedding}: Advancing Text Embedding and Reranking Through Foundation Models},
  year = {2025},
  eprint = {2506.05176},
  archivePrefix = {arXiv},
  url = {https://arxiv.org/abs/2506.05176}
}

@inproceedings{chen-etal-2024-m3,
  author = {Chen, Jianlv and Xiao, Shitao and Zhang, Peitian and Luo, Kun and Lian, Defu and Liu, Zheng},
  title = {{M3-Embedding}: Multi-Linguality, Multi-Functionality, Multi-Granularity Text Embeddings Through Self-Knowledge Distillation},
  booktitle = {Findings of the {A}ssociation for {C}omputational {L}inguistics: {ACL} 2024},
  month = {August},
  year = {2024},
  address = {Bangkok, Thailand},
  publisher = {Association for Computational Linguistics},
  pages = {2318--2335},
  doi = {10.18653/v1/2024.findings-acl.137},
  url = {https://aclanthology.org/2024.findings-acl.137/}
}

@inproceedings{cormack2009rrf,
  author = {Cormack, Gordon V. and Clarke, Charles L. A. and Buettcher, Stefan},
  title = {Reciprocal Rank Fusion Outperforms {Condorcet} and Individual Rank Learning Methods},
  booktitle = {Proceedings of the 32nd International ACM SIGIR Conference on Research and Development in Information Retrieval},
  year = {2009},
  publisher = {Association for Computing Machinery},
  pages = {758--759},
  doi = {10.1145/1571941.1572114},
  url = {https://doi.org/10.1145/1571941.1572114}
}

\clearpage
\appendix

\section{Classical Chinese and Esperanto Compared}
\label{app:contrast}

Table~\ref{tab:contrast} summarises the grammatical differences that matter most for translation \citep{hansen2025translation,bick2020esperanto}. In each row Esperanto requires a marking that Classical Chinese leaves to context, so the translator has to decide what the source does not state.

\begin{table*}[htbp]
\centering\small
\begin{tabular}{@{}p{0.17\textwidth}p{0.37\textwidth}p{0.40\textwidth}@{}}
\toprule
\textbf{Property} & \textbf{Classical Chinese} & \textbf{Esperanto} \\
\midrule
Word form & No inflection. A character keeps one form in every position. & Regular endings on every content word. \\
Word class & Often open. The same word can serve as noun, verb or modifier. & Marked by the ending: \textit{-o} noun, \textit{-a} adjective, \textit{-e} adverb, \textit{-i} infinitive. \\
Tense and mood & Unmarked. Time is inferred or shown by particles and adverbs. & Obligatory on finite verbs: \textit{-is} past, \textit{-as} present, \textit{-os} future, \textit{-us} conditional, \textit{-u} volitive. \\
Number & Unmarked on nouns. & Plural \textit{-j} on nouns and agreeing adjectives. \\
Grammatical roles & Shown by word order and context. & Direct object marked by \textit{-n}, which permits free word order. \\
Subject & Omitted when the reader can infer it. & Normally stated, by a noun or a pronoun such as \textit{mi}, \textit{li} or \textit{oni}. \\
Links between clauses & Frequently juxtaposed without a conjunction. & Usually explicit, for example \textit{ke} `that', \textit{se} `if', \textit{ĉar} `because'. \\
Writing & Characters without spaces. Most words have one syllable. & Alphabetic, with spaces. Words are built from roots and affixes. \\
\bottomrule
\end{tabular}
\caption{Grammatical differences between Classical Chinese and Esperanto that affect translation.}
\label{tab:contrast}
\end{table*}

\section{Data Resources}
\label{app:editions}
The Esperanto side of \corpus{} comes from four published bilingual books. The corpus uses the simplified-character source text printed in them.

\paragraph{Classical Chinese sources}
The translator based each translation on the following editions. Each link leads to a catalogue record.
\begin{itemize}\setlength{\itemsep}{1pt}
\item \textit{Mozi}: the annotated edition by Fang Yong, Zhonghua Book Company, 2011 [\href{https://books.google.com/books?id=S9OAlAEACAAJ}{Source}].
\item \textit{Zhuangzi}: no single base edition. The translator consulted several editions and commentaries, among them Guo Qingfan's \textit{Zhuangzi jishi} [\href{https://book.douban.com/subject/26871017/}{Source}] and Chen Guying's \textit{Zhuangzi jinzhu jinyi} [\href{https://book.douban.com/subject/26913495/}{Source}], both Zhonghua Book Company, 2016.
\item \textit{Mengzi}: Yang Bojun's \textit{Mengzi yizhu}, Zhonghua Book Company, 2010 [\href{https://book.douban.com/subject/1006624/}{Source}].
\item \textit{Xunzi}: Wang Xianqian's \textit{Xunzi jijie}, Zhonghua Book Company, 1988 [\href{https://books.google.com/books?id=BLQNAQAAMAAJ}{Source}].
\end{itemize}

\paragraph{Esperanto translations}
All four books are Chinese--Esperanto editions translated by Teruhiro Sasaki and belong to a series on Chinese culture compiled at Zaozhuang University. Each link leads to a page of the university or its Esperanto museum about the book.
\begin{itemize}\setlength{\itemsep}{1pt}
\item \textit{Mozi} [\href{https://e-muzeo.uzz.edu.cn/shown.asp?id=512}{Source}].
\item \textit{Zhuangzi} [\href{https://e-muzeo.uzz.edu.cn/shown.asp?id=664}{Source}].
\item \textit{Mengzi} [\href{https://e-muzeo.uzz.edu.cn/shown.asp?id=834}{Source}].
\item \textit{Xunzi} [\href{https://www.uzz.edu.cn/info/1026/26097.htm}{Source}].
\end{itemize}

\section{Experimental Details}
\label{app:setup}
We evaluate each system on the same 876 test groups. This appendix describes the conditions summarised in Section~\ref{sec:setup}.

\paragraph{Zero-Shot Translation}
We compare the 23 systems of Table~\ref{tab:main_results}. LLMs receive the entire group and decode greedily. NLLB translates each sentence with four-beam search, and we join the translations within each group. Appendix~\ref{app:models} gives the inference settings of every system and Appendix~\ref{app:prompts} the prompts.

\paragraph{Pivot Translation}
We test Qwen3-8B, Llama-3.1-8B, Qwen3.8-27B, Gemma-4-31B and Llama-3.3-70B. Each model first translates the source into Modern Chinese or English. The same model then translates the intermediate text into Esperanto. We score the resulting Esperanto text against the same reference as the direct translation.

\paragraph{Few-Shot Translation}
We give the same five LLMs and NLLB up to five translated groups from the pool. We either sample at random or rank groups by BM25 similarity \citep{robertson2009bm25} to the Classical Chinese input. Retrieval uses character unigrams and bigrams on the source side only. We place the closest match immediately before the query. An estimated token budget limits the number of examples (Appendix~\ref{app:prompts}).

NLLB takes no prompt. We prepend the source sides of the same examples to its encoder input and force their translations as the prefix of the decoder, dropping the least similar examples when the sequence becomes too long. Without a minimum output length, NLLB often stops at once and returns nothing. We therefore compare several settings on the first 100 development groups (Table~\ref{tab:nllbfs}) and report the best one with five examples in Table~\ref{tab:ft}. Beyond one example, more examples hurt in every setting. A single retrieved example raises the test score from 22.2 to 24.5, while five lower it to 11.6.

\begin{table}[htbp]
\centering\small
\setlength{\tabcolsep}{3pt}
\begin{tabular*}{\linewidth}{@{\extracolsep{\fill}}rllrrr@{}}
\toprule
 & & & \textbf{Dev} & \multicolumn{2}{c}{\textbf{Test}} \\
\cmidrule(lr){5-6}
Ex. & Unit & Min. & Retr. & Rand. & Retr. \\
\midrule
0 & sentence & none & 20.4 & \multicolumn{2}{c}{22.2} \\
0 & group & none & 19.4 & & \\
1 & sentence & none & 17.7 & & \\
1 & sentence & 0.5 & 20.5 & 22.0 & 24.5 \\
1 & group & none & 16.0 & & \\
1 & group & 0.5 & 18.1 & & \\
2 & sentence & 0.5 & 19.1 & & \\
2 & group & 0.5 & 15.7 & & \\
5 & sentence & none & 2.0 & & \\
5 & sentence & 0.5 & 9.4 & 9.8 & 8.9 \\
5 & sentence & 1.0 & 10.9 & 11.1 & 10.0 \\
5 & group & 0.5 & 9.7 & & \\
5 & group & 1.0 & \textbf{11.4} & \textbf{10.6} & \textbf{11.6} \\
\bottomrule
\end{tabular*}
\caption{NLLB chrF++ with 0 to 5 examples (Ex.), translating sentence by sentence or whole groups. \textit{Min.} is the minimum output length as a fraction of the source length in tokens. Bold marks the setting reported in Table~\ref{tab:ft}.}
\label{tab:nllbfs}
\end{table}

\paragraph{Embedding-Based Retrieval}
BM25 matches surface characters. To test whether semantic similarity finds more useful examples, we also rank the pool with two multilingual embedding models, BGE-M3 \citep{chen-etal-2024-m3} and Qwen3-Embedding-4B \citep{qwen3embedding}, again on the Classical Chinese side only. A hybrid fuses each of these rankings with that of BM25 by reciprocal rank \citep{cormack2009rrf}. The prompt and the number and order of examples stay the same. On the development set, the mean chrF++ of Qwen3-8B and Llama-3.1-8B is 31.7 with BM25, 30.8 with BGE-M3, 31.8 with Qwen3-Embedding-4B, and 31.8 and 31.9 with the two hybrids. We therefore run Qwen3-Embedding-4B on the test set.

The embedding model selects largely different passages: on average, 0.9 of its five examples are also among those of BM25. They are not more useful (Table~\ref{tab:dense}). The score falls for both 8B models and by 0.4 points on average, and the hybrid matches BM25. COMET-22 shows no mean difference from BM25 for either ($+$0.1 points each, with intervals that include zero). Shared terms and formulaic phrasing probably make surface overlap a sufficient criterion in this corpus. A few outputs of Qwen3.8-27B run into the generation limit, up to 14 with the hybrid. On the 854 groups where none does, it scores 38.8, 38.2 and 38.7 with BM25, embeddings and hybrid.

\begin{table}[htbp]
\centering\footnotesize
\setlength{\tabcolsep}{1.5pt}
\begin{tabular*}{\linewidth}{@{\extracolsep{\fill}}lrrr@{}}
\toprule
\textbf{Model} & BM25 & $\Delta$ Embedding & $\Delta$ Hybrid \\
\midrule
Qwen3-8B & 34.4 & \textbf{$-$0.7} {\scriptsize [$-$1.1, $-$0.3]} & 0.2 {\scriptsize [$-$0.1, 0.5]} \\
Llama-3.1-8B & 35.0 & \textbf{$-$0.6} {\scriptsize [$-$1.0, $-$0.3]} & 0.0 {\scriptsize [$-$0.3, 0.3]} \\
Qwen3.8-27B & 38.2 & 0.0 {\scriptsize [$-$0.6, 0.7]} & $-$0.5 {\scriptsize [$-$1.0, $-$0.0]} \\
Gemma-4-31B & 38.7 & $-$0.2 {\scriptsize [$-$0.5, 0.2]} & 0.2 {\scriptsize [$-$0.1, 0.6]} \\
Llama-3.3-70B & 37.2 & $-$0.3 {\scriptsize [$-$0.7, $-$0.1]} & 0.1 {\scriptsize [$-$0.1, 0.4]} \\
\midrule
Mean & 36.7 & $-$0.4 {\scriptsize [$-$0.6, $-$0.2]} & 0.0 {\scriptsize [$-$0.2, 0.2]} \\
\bottomrule
\end{tabular*}
\caption{Test chrF++ with five examples retrieved by BM25, and changes with Qwen3-Embedding-4B alone and fused with BM25, with 95\% chapter bootstrap intervals. Bold marks significant changes after Holm correction over the ten comparisons.}
\label{tab:dense}
\end{table}

\paragraph{Preceding Context}
A group is translated on its own, although its subject is often named in an earlier group. For the same five LLMs we therefore add the one, two or four source groups that precede the input in its chapter. The prompt marks them as context that must not be translated. The context is Classical Chinese only, so the condition requires no existing translation.

\paragraph{Fine-Tuning}
We update all NLLB parameters and apply LoRA \citep{hu2022lora} to the five LLMs. Each training example pairs a Classical Chinese group with its Esperanto translation. Every model is trained on all 5,069 groups of the pool with three seeds, and on 500, 1,000 and 2,500 groups with one seed. These sets are nested. To measure transfer to an unseen work, we remove one book at a time from training and development and evaluate Qwen3-8B on that book's test chapters. We select checkpoints by development loss and translate whole groups (Appendix~\ref{app:models}).

\paragraph{Evaluation}
Our primary metric is corpus chrF++ \citep{popovic-2015-chrf,chrfplus}. It compares character and word sequences, giving partial credit when two Esperanto words share a stem but differ in their endings. We also report BLEU \citep{papineni-etal-2002-bleu} with the \texttt{13a} tokenizer. We use sacreBLEU \citep{post-2018-call}, collapse whitespace in outputs and references and retain repetitions. As a learned metric we report COMET-22 \citep{rei-etal-2022-comet}, which scores each output against the source and the reference. The metric was not trained on judgements for either of our languages, so we keep chrF++ as primary. GPT-OSS-120B also rates each output, given the source and the reference (Appendix~\ref{app:judge}). Appendix~\ref{app:inference} describes the statistical analysis.

\paragraph{Source Style}
Our test set contains only 20 of the 720 technical groups. To compare writing styles, we therefore translate all 6,194 unflagged groups with three zero-shot models, Qwen3.8-27B, Gemma-4-31B and Llama-3.3-70B. These models use no examples from the pool. We fit a linear mixed-effects model to group-level chrF++ \citep{bates2015lme4}. Fixed effects include text type, book, system and seven standardised features. We use argumentation and the \textit{Mengzi} as reference categories and fit a random intercept for each chapter by restricted maximum likelihood.

To compare gains across styles, we return to the 876 test groups. We compare direct translation, retrieval and fine-tuning on Qwen3-8B and Llama-3.1-8B. We fit a text type by method interaction with controls for book, system and log length, using ordinary least squares with standard errors clustered by chapter.

\paragraph{Repetition}
Half of Aya-23-8B's Esperanto outputs reach the generation limit, often through repetition. Automatically removing repeated sequences can also remove deliberate parallel phrasing. For example, trimming apparent loops lowers NLLB's score from 22.2 to 21.5 chrF++. We retain the raw translations for all comparisons.

\section{Evaluation Splits}
\label{app:splits}

The 51 units of the \textit{Mozi} cover all 53 extant chapters, because each of the two \textit{Canons} is paired with its \textit{Explanation}.
The most frequent reasons for flagging groups are pending interpretation (181), discrepancies in meaning (166) or scope (55), and characters needing verification (48). Table~\ref{tab:splits} gives split sizes after excluding flagged groups.
We shuffle chapter units within books, grouping \textit{Mozi} series ending in 上, 中 or 下 unless the chapter name already joins texts with a slash. Each shuffled unit goes to test if the target of 200 groups has not been reached and the unit fits both size constraints. Otherwise we try development (target 50), then the pool. Neither split may exceed 150\% of its target. The script's default maximum test unit is 34\% of the target. This design limits the representation of long chapters.

\begin{table}[htbp]
\centering
\small
\begin{tabular}{lrrrr}
\toprule
\textbf{Text} & \textbf{Test (ch.)} & \textbf{Dev (ch.)} & \textbf{Pool} & \textbf{Flagged} \\
\midrule
\textit{Mozi}     & 208 (9) & 52 (1) & 1,304 & 116 \\
\textit{Zhuangzi} & 214 (6) & 60 (2) &   953 & 85 \\
\textit{Mengzi}   & 240 (4) & 63 (1) &   526 & 19 \\
\textit{Xunzi}    & 214 (6) & 74 (1) & 2,286 & 276 \\
\midrule
\textbf{Total}    & 876 & 249 & 5,069 & 496 \\
\bottomrule
\end{tabular}
\caption{Chapter-level splits of \corpus{}. Numbers of chapters in parentheses.}
\label{tab:splits}
\end{table}

\section{Style Annotation Guidelines and Feature Definitions}
\label{app:style}

\paragraph{Type boundaries}
Table~\ref{tab:typesources} describes the five types and Table~\ref{tab:examples} gives one example of each. We classify groups by dominant content. An extended argument introduced by a speech formula is argumentation. An embedded conversation in a story does not by itself change the narrative label.
A sustained claim, inference or rebuttal is \emph{argumentation}. An exchange whose turns depend on one another is \emph{dialogue}. A sequence of events or an illustrative fable is \emph{narrative}, even if the characters speak. A passage dominated by metrical or rhymed lines or quotations from the \textit{Book of Songs} is \emph{verse}. A definition, formal canon or procedural instruction is \emph{technical and logical} when precision of the rule or operation is its main purpose. Parallel syntax alone does not establish verse.
\begin{table*}[htbp]
\centering\small
\begin{tabular*}{\textwidth}{@{\extracolsep{\fill}}lp{0.33\textwidth}p{0.42\textwidth}@{}}
\toprule
\textbf{Type} & \textbf{Content} & \textbf{Typical sources} \\
\midrule
Argumentation & sustained claims, inference and rebuttal & 《墨子·兼爱》, 《荀子·劝学》 \\
Dialogue & exchanges whose turns depend on one another & exchanges in the \textit{Mengzi}; 《墨子·耕柱》 \\
Narrative and allegory & events and illustrative stories & stories in the \textit{Zhuangzi}; embedded stories \\
Verse & rhymed or metrical lines, quoted odes & 《荀子·赋》《成相》; quotations from the \textit{Book of Songs} \\
Technical and logical & definitions, canons and procedures & defence chapters and \textit{Canons} of the \textit{Mozi} \\
\bottomrule
\end{tabular*}
\caption{The five text types and where they typically occur.}
\label{tab:typesources}
\end{table*}

\begin{table*}[htbp]
\centering\small
\renewcommand{\arraystretch}{1.25}
\begin{tabular*}{\textwidth}{@{\extracolsep{\fill}}>{\raggedright\arraybackslash}p{0.11\textwidth}>{\raggedright\arraybackslash}p{0.22\textwidth}>{\raggedright\arraybackslash}p{0.31\textwidth}>{\raggedright\arraybackslash}p{0.28\textwidth}@{}}
\toprule
\textbf{Type} & \textbf{Classical Chinese} & \textbf{Esperanto reference} & \textbf{English gloss} \\
\midrule
Argumentation\newline 《荀子·劝学》 & 君子之学也，以美其身；小人之学也，以为禽犊。 & Ke noblulo lernas, tio estas por beligi sin mem; ke malgrandulo lernas, tio estas por fariĝi oferota bovo. & The noble man studies to refine his own person; the petty man studies to turn himself into an offering of fowl and calves. \\
Dialogue\newline 《孟子·滕文公下》 & 且子食志乎？食功乎？”曰：“食志。” & Ĉu vi donas al li manĝi pro la strebo? aŭ pro la merito?'' Peng Geng diris: ``Pro la strebo.'' & ``Besides, do you feed a man for his intention or for his achievement?'' He said: ``For his intention.'' \\
Narrative\newline 《庄子·秋水》 & 庄子与惠子游于濠梁之上。庄子曰：「{\rarecjk 儵}鱼出游从容，是鱼乐也。」 & Zhuangzi kaj Huizi estis kune promenantaj laŭ vadŝtono ĉe rivero Hao. Zhuangzi diris: ``Kiel trankvile naĝas fokseno! La fiŝo ĝojas.'' & Zhuangzi and Huizi were strolling above the dam of the Hao. Zhuangzi said: ``The minnows swim about at their ease. That is the joy of fish.'' \\
Verse\newline 《荀子·成相》 & 得后稷，五谷殖，夔为乐正鸟兽服。契为司徒，民知孝弟尊有德。 & Kiam ekservis agronomo Hou Ji, kvin cerealoj ekabundis. Kiam estis investita muzikisto Kui, eĉ birdoj kaj bestoj submetiĝis. Kiam Xie fariĝis popolgvidanto, la popolo komprenis pri la fila pietato kaj la obeo de pli juna frato al la pliaĝa kaj respektis la virtan. & Hou Ji was found, and the five grains flourished; Kui became director of music, and birds and beasts submitted. Xie became minister of instruction, and the people knew filial and fraternal duty and honoured the virtuous. \\
Technical\newline 《墨子·经说上》 & 墙外之利害，未可知也，趋之而得力，则弗趋也，是以所疑止所欲也。 & Interalie, estas ne sciate pri merito-malmerito ekstere de kastelmuro. Eble, se li eliros eksteren, gajnos monon. Sed li decidis ne eliri, ĉar li, suspektante, forlasis la deziratan. & What lies beyond the wall, benefit or harm, cannot yet be known. If he would gain by running there and yet does not run, what he doubts is stopping what he desires. \\
\bottomrule
\end{tabular*}
\caption{One example group per text type from the pool, with the Esperanto reference and our English gloss of the source. The reference names speakers and subjects that the source leaves implicit, such as \textit{Peng Geng} in the dialogue and \textit{li} `he' in the technical passage. We normalised spacing and quotation marks in the Esperanto.}
\label{tab:examples}
\end{table*}

\paragraph{Feature extraction}
We split traditional-script text at Chinese or ASCII commas, full stops, semicolons, colons, question marks and exclamation marks, remove surrounding marks and keep clauses containing Han characters. Identical clause strings share a parse. The default encoder is \texttt{roberta-classical-chinese-base-char}. We compute the following features at group level.
\textbf{Parallelism} is the fraction of adjacent clause pairs with identical UPOS sequences of at least three tokens.
\textbf{Subject ellipsis} is the fraction of clauses rooted in a verb or adjective that lack a direct dependent whose relation starts with \texttt{nsubj} or \texttt{csubj}. Both fractions default to zero for empty denominators.
\textbf{Questions} are flagged by an interrogative tag (疑問) or a clause-final particle tag (句末) with a question mark.
\textbf{Quotation} flags formulae such as 诗云, 书曰, 易曰 or 传曰 and short bracketed titles followed by 云, 曰 or 之.
\textbf{Rare characters} are the fraction of Han characters occurring at most five times across the four complete works, including flagged material.
\textbf{Proper-name density} is the share of parsed characters covered by tokens tagged \texttt{PROPN}.
\textbf{Length} is $\log(\max(1,n))$ for $n$ parsed tokens. The mixed model standardises all seven measures, including binary flags, before exclusions.
\paragraph{Precision of stored scores}
The style regressions use group-level chrF++ rounded to two decimal places. We also fit separate models for each system and an ordinary least squares model with chapter-clustered errors.

\paragraph{Parser validation}
We identify the \textit{Mengzi} sentences in UD Kyoto by sentence identifier prefix. The test split contains 974 such sentences. We have not independently established whether the released parser excluded this split during training.
Segmentation matches the gold tokens in 99.0\% of sentences. On these matching sentences only, UPOS accuracy is 94.4\%, UAS is 98.0 and LAS is 96.1. Character-level proper-name F1 is 97.7. The ellipsis proxy reaches 96.9 F1 against the same rule applied to gold parses. This measures agreement with a syntactic proxy for ellipsis.

\section{Surface Features and Translation Quality}
\label{app:surface}
\begin{figure*}[htbp]
\centering
\includegraphics[width=\textwidth]{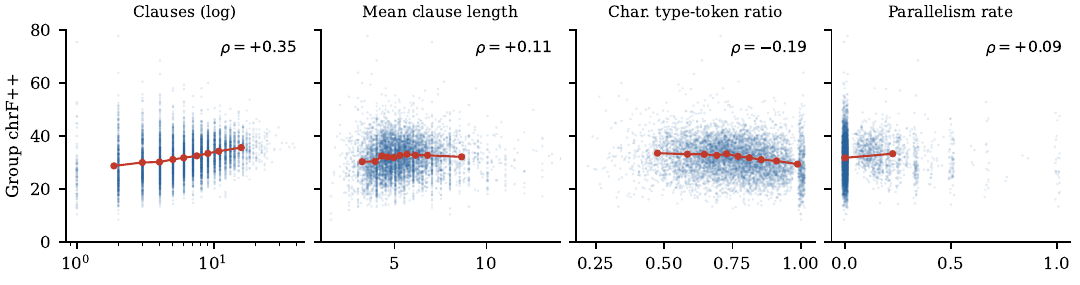}
\caption{Four further source features and group-level chrF++ for the 6,194 groups (mean of three zero-shot systems), drawn as in Figure~\ref{fig:style_effects}. For parallelism, where most values are zero, the line joins the means of the groups with and without the feature.}
\label{fig:scatter}
\end{figure*}

The style analysis uses features that need a parser. Here we add features that can be read off the text: the number of characters, clauses and words, the mean clause length, the character type--token ratio, and the number of Esperanto reference words per source character. Figures~\ref{fig:style_effects} and~\ref{fig:scatter} plot eight features against group-level chrF++, averaged over the three zero-shot systems of the style analysis, and Table~\ref{tab:surface} gives rank correlations.

\begin{table}[htbp]
\centering\small
\begin{tabular*}{\linewidth}{@{\extracolsep{\fill}}lrr@{}}
\toprule
\textbf{Feature} & \textbf{Median} & $\rho$ \\
\midrule
Characters & 32 & $+0.38$ \\
Tokens & 32 & $+0.38$ \\
Clauses & 6 & $+0.35$ \\
Reference words & 39 & $+0.34$ \\
Mean word length (characters) & 1.00 & $+0.16$ \\
Mean clause length (characters) & 5.2 & $+0.11$ \\
Four-character clause rate & 0.20 & $+0.01$ \\
Function-word rate & 0.24 & $-0.00$ \\
Reference words per character & 1.18 & $-0.13$ \\
Character type--token ratio & 0.75 & $-0.19$ \\
\midrule
Proper-name density & 0.00 & $+0.25$ \\
Question rate & 0.00 & $+0.13$ \\
Parallelism rate & 0.00 & $+0.09$ \\
Rare-character rate & 0.00 & $+0.04$ \\
Quotation formulae & 0.00 & $-0.06$ \\
Subject ellipsis rate & 0.50 & $-0.11$ \\
\bottomrule
\end{tabular*}
\caption{Spearman correlation of each source feature with group-level chrF++ over 6,194 groups. Surface features are above the rule and the stylistic features of Section~\ref{sec:style} below it. All correlations except those of the four-character and function-word rates differ from zero at $p<0.01$.}
\label{tab:surface}
\end{table}

Length is the strongest single correlate. The counts of characters, tokens, clauses and reference words measure nearly the same property (pairwise $\rho\geq0.89$), and mean chrF++ rises from 29.1 in the shortest fifth of the groups (at most 18 characters) to 35.3 in the longest fifth (more than 54). Part of this trend may come from the metric, since a single differing word costs a short output a larger share of its n-grams. Two features point to difficulty that length does not explain. Groups with a higher character type--token ratio score lower, and so do groups whose reference needs more Esperanto words per source character. The fifth of the groups with the highest expansion (more than 1.39 words per character) averages 30.0 chrF++, against 33.1 for the middle fifths. A high expansion means that the translator had to spell out much that the source leaves implicit, the property that separates the two languages (Appendix~\ref{app:contrast}).

\section{Groups With and Without Each Feature}
\label{app:features}

Table~\ref{tab:featpresence} compares the 6,194 unflagged groups by the presence of each source feature, pooling the three zero-shot systems. Raw differences mix the feature with length. Groups with an omitted subject are longer than groups without one and score 0.8 points higher before adjustment, but 1.5 points lower once length, book and system are held fixed. Groups in which every predicate lacks a subject have the lowest mean score (29.4 chrF++, 816 groups), compared with 31.3 for groups in which no predicate lacks one (810 groups).

\begin{table}[htbp]
\centering\small
\setlength{\tabcolsep}{2.5pt}
\begin{tabular}{@{}lrrrrr@{}}
\toprule
\textbf{Feature} & \textbf{Groups} & \textbf{With} & \textbf{Without} & \textbf{Adj.\ $\Delta$} & $p$ \\
\midrule
Parallelism & 1,190 & 33.3 & 31.7 & $+0.2$ & 0.37 \\
Omitted subject & 5,384 & 32.1 & 31.3 & $-1.5$ & $<$0.001 \\
Question & 1,750 & 33.4 & 31.4 & $+0.9$ & $<$0.001 \\
Quotation & 213 & 30.1 & 32.1 & $-2.1$ & $<$0.001 \\
Rare character & 2,045 & 32.6 & 31.7 & $-0.9$ & $<$0.001 \\
Proper name & 2,273 & 34.0 & 30.9 & $+2.0$ & $<$0.001 \\
\bottomrule
\end{tabular}
\caption{Mean group-level chrF++ for groups with and without each feature. The adjusted difference controls for log length, book and system, with standard errors clustered by chapter.}
\label{tab:featpresence}
\end{table}

\begin{table}[htbp]
\centering\small
\setlength{\tabcolsep}{4pt}
\begin{tabular*}{\linewidth}{@{\extracolsep{\fill}}llrr@{}}
\toprule
\textbf{Pronoun} & \textbf{Gloss} & \textbf{In reference} & \textbf{Recovered} \\
\midrule
\textit{mi} & I & 2,622 & 75.9\% \\
\textit{vi} & you & 1,923 & 58.1\% \\
\textit{li} & he & 3,108 & 56.2\% \\
\textit{oni} & one & 3,033 & 53.2\% \\
\textit{ili} & they & 1,992 & 50.6\% \\
\textit{ĝi} & it & 906 & 47.8\% \\
\textit{ŝi} & she & 66 & 19.7\% \\
\textit{ni} & we & 531 & 15.8\% \\
\bottomrule
\end{tabular*}
\caption{Subject pronouns in the reference and the share of outputs that contain the same pronoun as a subject. Counts are output--group pairs over three zero-shot systems, for groups whose source omits at least one subject.}
\label{tab:pronouns}
\end{table}

\section{Models and Licenses}
\label{app:models}
Table~\ref{tab:repos} lists the source and version of every system.

\begin{table*}[t]
\centering\small
\setlength{\tabcolsep}{2.5pt}\footnotesize
\begin{tabular}{@{}llll@{}}
\toprule
Model & Repository or API name & Revision or version & Licence \\
\midrule
NLLB-200-3.3B & \texttt{facebook/nllb-200-3.3B} & \texttt{1a07f7d19589} & CC BY-NC 4.0 \\
MADLAD-400-7B-MT & \texttt{google/madlad400-7b-mt} & \texttt{1ff63ce7ddd5} & Apache 2.0 \\
Aya-23-8B & \texttt{CohereLabs/aya-23-8B} & \texttt{89da1a0ed02d} & CC BY-NC 4.0 \\
GLM-4-9B & \texttt{zai-org/glm-4-9b-chat} & \texttt{bd8234fe5e0c} & GLM-4 \\
Llama-3.1-8B & \texttt{meta-llama/Llama-3.1-8B-Instruct} & \texttt{0e9e39f249a1} & Llama 3.1 \\
Llama-3.3-70B & \texttt{meta-llama/Llama-3.3-70B-Instruct} & \texttt{6f6073b42301} & Llama 3.3 \\
Gemma-2-9B & \texttt{google/gemma-2-9b-it} & \texttt{11c9b309abf7} & Gemma \\
Gemma-4-12B & \texttt{google/gemma-4-12B-it} & \texttt{43c9d014b231} & Apache 2.0 \\
Gemma-4-31B & \texttt{google/gemma-4-31B-it} & \texttt{842da3794eaa} & Apache 2.0 \\
Qwen3-8B & \texttt{Qwen/Qwen3-8B} & \texttt{b968826d9c46} & Apache 2.0 \\
Qwen3-14B & \texttt{Qwen/Qwen3-14B} & \texttt{40c069824f42} & Apache 2.0 \\
Qwen3-32B & \texttt{Qwen/Qwen3-32B} & \texttt{9216db5781bf} & Apache 2.0 \\
Qwen3.8-27B & \texttt{Qwen/Qwen3.8-27B} & \texttt{37561816e66b} & Apache 2.0 \\
Qwen4-35B-A3B & \texttt{Qwen/Qwen4-35B-A3B} & \texttt{c93e56b88723} & Apache 2.0 \\
Hy-MT3-7B & \texttt{tencent/Hy-MT3-7B} & \texttt{769b1a2c00af} & Apache 2.0 \\
Hy-MT3-30B-A3B & \texttt{tencent/Hy-MT3-30B-A3B} & \texttt{e49cfa2853de} & Apache 2.0 \\
Index-Translate-9B & \texttt{IndexTeam/Index-Translate-9B} & \texttt{4e06279e6235} & Apache 2.0 \\
Index-Translate-35B-A3B & \texttt{IndexTeam/Index-Translate-35B-A3B-preview} & \texttt{7e4029e0df84} & Apache 2.0 \\
Xunzi-Qwen1.5-7B & \texttt{Xunzillm4cc/Xunzi-Qwen1.5-7B} & \texttt{ba40f555b638} & Unspecified \\
Qwen3-Embedding-4B & \texttt{Qwen/Qwen3-Embedding-4B} & \texttt{5cf2132abc99} & Apache 2.0 \\
BGE-M3 & \texttt{BAAI/bge-m3} & \texttt{5617a9f61b02} & MIT \\
GPT-OSS-120B & \texttt{openai/gpt-oss-120b} & \texttt{b5c939de8f75} & Apache 2.0 \\
DeepSeek-V4-Pro & \texttt{deepseek-v4-pro} & \texttt{DeepSeek-V4-Pro-0813} & MIT (via API) \\
Gemini-3.8-Flash & \texttt{gemini-3.8-flash} & not reported & API \\
Gemini Pro & \texttt{gemini-pro-latest} & not reported & API \\
Google Translate & \texttt{GOOGLETRANSLATE (Google Sheets)} & not reported & API \\
\bottomrule
\end{tabular}
\caption{Source and version of every system and of the two embedding models. Xunzi is hosted on ModelScope and the other repositories on Hugging Face, where revisions are the first twelve characters of the commit hash. GPT-OSS-120B \citep{gptoss} serves as judge, inserts omitted subjects and induces the instruction.}
\label{tab:repos}
\end{table*}

\paragraph{Inference settings}
All systems translate the same 876 test groups. Unless stated otherwise, local LLMs run in vLLM \citep{kwon2023vllm} with our direct prompt, greedy decoding, thinking disabled where the chat interface allows it and up to 600 new tokens per group, or 2,048 for Qwen3.8-27B and GPT-OSS-120B to accommodate reasoning. We strip reasoning traces, channel markers and leading translation labels. The LoRA runs use the same prompt.

The encoder--decoder models use four beams and no prompt. NLLB receives the codes \texttt{zho\_Hans} and \texttt{epo\_Latn} and translates sentence by sentence, with limits of 256 input and 256 output tokens. MADLAD-400 receives the tag \texttt{<2eo>} followed by the whole group.

Hy-MT3 and Index-Translate use the translation templates of their model cards. The Hy-MT3 template names only the target language, and for Index-Translate we give Classical Chinese as the source language. With our direct prompt instead, chrF++ is 34.2 for Hy-MT3-7B, 35.4 for Hy-MT3-30B-A3B, 35.2 for Index-Translate-9B and 35.6 for Index-Translate-35B-A3B. Xunzi is a base model and uses a completion prompt. Hy-MT3-30B-A3B and Qwen4-35B-A3B run in the development version of Hugging Face \texttt{transformers} \citep{wolf-etal-2020-transformers}, because our vLLM release cannot serve them in our setup.

The proprietary models and APIs were queried in December 2026 and received only the Classical Chinese source. Gemini-3.8-Flash and Gemini Pro use the direct prompt, temperature zero and default reasoning. DeepSeek-V4-Pro has 1.6T parameters, too many for us to run locally, and uses the direct prompt, temperature zero and no thinking. Google Translate takes no prompt, and its source language is set to simplified Chinese (\texttt{zh-CN}). These services can change without notice, so their scores are a snapshot.

\paragraph{Fine-tuning settings}
For each run, we use one training example per aligned group. We use rank 16, $\alpha=32$ and dropout 0.05 for LoRA on the attention and MLP projections, which for Qwen3.8-27B include those of its linear-attention layers. We train with AdamW at $2\times10^{-4}$, three epochs and batches of four accumulated over eight steps. We mask the prompt for the loss and use a nominal 1,024-token limit. Long prompts can exceed this limit when the script retains at least eight available target tokens.

For NLLB, we train for up to five epochs with Adafactor at $5\times10^{-5}$ and a 512-token input and label limit. Both architectures use 3\% warm-up followed by cosine decay, gradient clipping at norm 1 and a fixed shuffle. The script deletes checkpoints after decoding. In the full-pool runs, development loss was lowest after the first epoch for Llama-3.3-70B and after the second for the other models.

\begin{table}[htbp]
\centering\small
\begin{tabular*}{\linewidth}{@{\extracolsep{\fill}}lrrr@{}}
\toprule
\textbf{Test book} & Direct & Held out & All books \\
\midrule
\textit{Mozi} & 30.4 & 34.2 & 37.5 \\
\textit{Zhuangzi} & 29.4 & 35.9 & 38.2 \\
\textit{Mengzi} & 28.1 & 37.0 & 37.8 \\
\textit{Xunzi} & 26.9 & 32.8 & 35.2 \\
\bottomrule
\end{tabular*}
\caption{Qwen3-8B chrF++ on the test chapters of each book. \textit{Held out} trains without that book (one seed). \textit{All books} trains on the full pool (three seeds).}
\label{tab:heldout}
\end{table}

\section{Preceding Source Context and Subject Restoration}
\label{app:context}

\begin{table}[htbp]
\centering\small
\begin{tabular*}{\linewidth}{@{\extracolsep{\fill}}lrrrr@{}}
\toprule
 & & \multicolumn{3}{c}{Preceding groups} \\
\cmidrule(lr){3-5}
\textbf{Model} & Direct & 1 & 2 & 4 \\
\midrule
Qwen3-8B & 28.9 & 27.5 & 27.4 & 27.7 \\
Llama-3.1-8B & 29.7 & 29.7 & 29.3 & 28.4 \\
Qwen3.8-27B & 34.6 & 34.9 & 35.0 & \textbf{35.1} \\
Gemma-4-31B & 34.0 & 34.3 & 34.4 & 34.4 \\
Llama-3.3-70B & 33.0 & 32.9 & 32.9 & 32.9 \\
\bottomrule
\end{tabular*}
\caption{Test chrF++ when the prompt also contains the preceding source groups of the same chapter.}
\label{tab:context}
\end{table}

Table~\ref{tab:subj_models} gives the subject-restoration results of Section~\ref{sec:results} for each model, and Appendix~\ref{app:prompts} gives the prompts. Intervals are 95\% chapter-bootstrap intervals (1,000 resamples) for the chrF++ difference from zero-shot.

\begin{table*}[htbp]
\centering\small
\begin{tabular*}{\textwidth}{@{\extracolsep{\fill}}llrrrrr@{}}
\toprule
\textbf{Model} & \textbf{Condition} & chrF++ & $\Delta$ (95\% CI) & chrF++$_S$ & COMET & Same$_S$ \\
\midrule
Qwen3-8B & Zero-shot & 28.9 & & 29.4 & 65.3 & 26.6 \\
 & Self-restoration & 27.7 & $-$1.2 ($-$1.8, $-$0.6) & 28.0 & 62.7 & 20.9 \\
 & GPT-OSS restoration & 28.5 & $-$0.4 ($-$0.9, $+$0.1) & 29.0 & 63.3 & 20.0 \\
 & Oracle pronouns & 28.8 & $-$0.0 ($-$0.5, $+$0.5) & 29.3 & 64.9 & 40.6 \\
\midrule
Llama-3.1-8B & Zero-shot & 29.7 & & 30.1 & 68.1 & 25.9 \\
 & Self-restoration & 29.3 & $-$0.4 ($-$0.7, $-$0.0) & 29.7 & 67.9 & 20.6 \\
 & GPT-OSS restoration & 29.9 & $+$0.2 ($-$0.2, $+$0.7) & 30.4 & 67.7 & 19.1 \\
 & Oracle pronouns & 29.9 & $+$0.1 ($-$0.3, $+$0.6) & 30.4 & 68.6 & 32.8 \\
\midrule
Qwen3.8-27B & Zero-shot & 34.6 & & 35.1 & 75.0 & 29.7 \\
 & Self-restoration & 33.9 & $-$0.7 ($-$0.9, $-$0.4) & 34.3 & 72.5 & 25.0 \\
 & GPT-OSS restoration & 34.7 & $+$0.1 ($-$0.1, $+$0.3) & 35.1 & 74.7 & 27.5 \\
 & Oracle pronouns & 34.5 & $-$0.0 ($-$0.2, $+$0.1) & 35.1 & 74.6 & 39.2 \\
\midrule
Gemma-4-31B & Zero-shot & 34.0 & & 34.4 & 74.5 & 28.2 \\
 & Self-restoration & 33.7 & $-$0.3 ($-$0.7, $+$0.0) & 34.0 & 73.0 & 28.1 \\
 & GPT-OSS restoration & 34.2 & $+$0.2 ($-$0.1, $+$0.7) & 34.7 & 73.6 & 28.6 \\
 & Oracle pronouns & 34.3 & $+$0.4 ($+$0.1, $+$0.8) & 34.9 & 74.7 & 47.0 \\
\midrule
Llama-3.3-70B & Zero-shot & 33.0 & & 33.4 & 73.3 & 27.7 \\
 & Self-restoration & 32.6 & $-$0.3 ($-$0.6, $-$0.1) & 33.1 & 71.0 & 19.3 \\
 & GPT-OSS restoration & 32.8 & $-$0.2 ($-$0.4, $+$0.0) & 33.3 & 72.6 & 21.5 \\
 & Oracle pronouns & 33.2 & $+$0.2 ($-$0.0, $+$0.4) & 33.6 & 73.5 & 55.0 \\
\bottomrule
\end{tabular*}
\caption{Subject restoration per model on the 876 test groups. $S$, chrF++$_S$ and Same$_S$ are defined as in Table~\ref{tab:subj}. GPT-OSS-120B inserted subjects in 755 groups (2,969 insertions); in 81 groups its rewriting changed the source characters, and these groups keep the original source.}
\label{tab:subj_models}
\end{table*}

\section{Instruction Induction}
\label{app:induced}
The instruction is induced in three steps, all with GPT-OSS-120B run locally at temperature zero. First, we draw 40 batches of 24 groups from the pool, six from each book, and ask the model for notes on the translator's conventions under six headings: recurring terms, names and titles, supplied subjects, sentence division and connectives, quotation and punctuation, and register. The model is told not to copy sentences. Second, the 40 sets of notes are merged in groups of eight and then into one set, keeping conventions that recur. Third, the model rewrites the merged notes as a numbered list of rules and, separately, extracts a glossary. No test or development group is read at any step. Appendix~\ref{app:prompts} gives the resulting prompt.

Table~\ref{tab:induced_dev} reports development and test scores. On the development set the rules give the highest mean over the four models, so we treat them as the selected instruction. Their test gains have chapter-bootstrap 95\% intervals of 0.7 to 1.6 points for Gemma-4-31B, 0.7 to 1.2 for Llama-3.3-70B and 0.1 to 1.3 for Qwen3.8-27B, and the loss of GPT-OSS-120B has an interval of 0.5 to 2.8. With both additions, Qwen3.8-27B reaches the generation limit on 17 groups, which lowers its development score. GPT-OSS-120B reaches the limit of 2,048 tokens, which includes its reasoning, on 10 groups with the direct prompt and on 30 to 37 with the induced instructions.

\begin{table}[htbp]
\centering\small
\begin{tabular*}{\linewidth}{@{\extracolsep{\fill}}llrrr@{}}
\toprule
\textbf{Model} & \textbf{Instruction} & Dev & Test & BLEU \\
\midrule
Qwen3.8-27B & Direct & 33.0 & 34.6 & 7.3 \\
 & Rules & 32.9 & 35.2 & 8.3 \\
 & Glossary & 33.4 & 35.0 & 7.5 \\
 & Both & 29.5 & 35.1 & 7.6 \\
Gemma-4-31B & Direct & 32.3 & 34.1 & 6.9 \\
 & Rules & 33.3 & 35.3 & 7.6 \\
 & Glossary & 32.5 & 34.8 & 7.5 \\
 & Both & 33.1 & 35.5 & 7.8 \\
Llama-3.3-70B & Direct & 31.3 & 33.0 & 6.2 \\
 & Rules & 32.3 & 33.9 & 6.5 \\
 & Glossary & 31.5 & 33.5 & 6.4 \\
 & Both & 32.4 & 34.1 & 6.8 \\
GPT-OSS-120B & Direct & 30.9 & 32.6 & 6.7 \\
 & Rules & 30.5 & 30.9 & 4.7 \\
 & Glossary & 30.0 & 30.9 & 4.6 \\
 & Both & 31.4 & 31.2 & 4.6 \\
\bottomrule
\end{tabular*}
\caption{Induced instructions on the development (249 groups) and test (876 groups) sets. Dev and Test are corpus chrF++, and BLEU is on the test set.}
\label{tab:induced_dev}
\end{table}

\section{Rating with an LLM Judge}
\label{app:judge}
The judge has to read the Esperanto translations, so to protect their copyright we use only GPT-OSS-120B, run locally. It receives the Classical Chinese group, the published reference and one Esperanto output, and rates the output on three five-point scales for adequacy, fluency and terminology. The prompt (Appendix~\ref{app:prompts}) states that the reference is one correct translation among several and that a different wording alone should not lower a rating. LLM judges can favour their own output, so we do not rate GPT-OSS-120B's translations.

\begin{table}[htbp]
\centering\small
\setlength{\tabcolsep}{2.5pt}
\begin{tabular*}{\linewidth}{@{\extracolsep{\fill}}lrrrrr@{}}
\toprule
\textbf{Translation} & chrF++ & COMET & Ad. & Fl. & Te. \\
\midrule
Qwen3-8B & 28.9 & 65.3 & 2.25 & 2.72 & 2.39 \\
\quad retrieval & 34.4 & 69.9 & 2.59 & 2.89 & 2.88 \\
\quad fine-tuned & \textbf{37.4} & \textbf{73.3} & \textbf{2.79} & \textbf{3.15} & \textbf{3.19} \\
Llama-3.1-8B & 29.7 & 68.1 & 2.35 & 3.06 & 2.69 \\
\quad retrieval & 35.0 & 72.5 & 2.65 & \textbf{3.31} & 3.21 \\
\quad fine-tuned & \textbf{37.2} & \textbf{73.7} & \textbf{2.73} & 3.23 & \textbf{3.24} \\
Qwen3.8-27B & 34.6 & 75.0 & \textbf{3.61} & \textbf{3.57} & 3.68 \\
\quad retrieval & 38.2 & 75.8 & 3.57 & 3.48 & \textbf{3.77} \\
\quad fine-tuned & \textbf{40.9} & \textbf{76.7} & 3.33 & 3.39 & 3.67 \\
Gemma-4-31B & 34.0 & 74.5 & 3.51 & 3.32 & 3.49 \\
\quad retrieval & 38.7 & \textbf{76.7} & \textbf{3.59} & \textbf{3.41} & \textbf{3.67} \\
\quad fine-tuned & \textbf{40.5} & 76.4 & 3.29 & 3.40 & 3.62 \\
Llama-3.3-70B & 33.0 & 73.3 & 3.29 & 3.37 & 3.44 \\
\quad retrieval & 37.2 & 75.4 & \textbf{3.48} & 3.40 & \textbf{3.72} \\
\quad fine-tuned & \textbf{38.7} & \textbf{75.5} & 3.22 & \textbf{3.49} & 3.61 \\
\bottomrule
\end{tabular*}
\caption{Metrics and mean ratings from 1 to 5 for adequacy (Ad.), fluency (Fl.) and terminology (Te.) by GPT-OSS-120B, for direct translation, retrieval and fine-tuning on the full pool. Fine-tuned rows average three seeds. Bold marks the best condition of each model.}
\label{tab:judgedims}
\end{table}

Table~\ref{tab:judgedims} compares direct translation, retrieval and fine-tuning. For the 8B models the judge agrees with chrF++. Fine-tuning raises adequacy over retrieval by 0.20 points for Qwen3-8B (95\% chapter-bootstrap interval 0.12 to 0.27) and by 0.08 for Llama-3.1-8B (0.01 to 0.15). For the larger models it lowers adequacy, by 0.23 points for Qwen3.8-27B (0.15 to 0.32), 0.30 for Gemma-4-31B (0.22 to 0.36) and 0.26 for Llama-3.3-70B (0.21 to 0.32). Fine-tuned Qwen3.8-27B and Gemma-4-31B are also rated less adequate than their own direct translations, by 0.28 (0.20 to 0.35) and 0.22 (0.16 to 0.29). Their outputs move closer to the translator's wording, but the judge does not find that they convey more of the source. Retrieval raises adequacy for every model except Qwen3.8-27B, where the interval of the change includes zero.

The adequacy scale separates strong from weak systems, from 4.00 for Gemini-3.8-Flash to 1.03 for MADLAD-400 (Table~\ref{tab:main_results}). As a control, we gave the judge 100 test groups with the published translation of the following group, and mean adequacy fell to 1.07. The other two scales are harder to interpret. MADLAD-400 receives 3.60 for fluency and 3.01 for terminology, so we rely mainly on adequacy.

Over the 46 rated conditions, counting each seed separately, the mean ratings correlate with mean group chrF++ at $r=0.73$ for adequacy, 0.71 for fluency and 0.75 for terminology, and with COMET-22 at 0.85, 0.83 and 0.83. For individual groups the Kendall correlation with chrF++ is 0.29, 0.15 and 0.21, and with COMET-22 0.44, 0.28 and 0.32. The judge returned no parseable rating for 176 of the 40,296 rated outputs, and we average over the rest.

\section{Statistical Protocol}
\label{app:inference}

We use 10,000 paired bootstrap replicates \citep{koehn-2004-statistical}. Within each book we draw as many chapters as in its test split, with replacement. We include all groups of each sampled chapter and reuse its multiplicity across systems. For each draw we recompute corpus metrics from pooled counts. The 2.5th and 97.5th percentiles give intervals for scores and paired differences. The full-pool fine-tuning statistic averages the three seed scores within each draw, conditional on those seeds. The standard deviation of chrF++ across seeds is 0.5 for Llama-3.3-70B and at most 0.2 for the other models.

Fine-tuning exceeds retrieval in chrF++ by 3.0 points for Qwen3-8B [2.4, 3.5], 2.2 for Llama-3.1-8B [1.8, 2.7], 2.8 for Qwen3.8-27B [2.1, 3.4], 1.8 for Gemma-4-31B [1.3, 2.3] and 1.5 for Llama-3.3-70B [1.1, 2.0]. For COMET-22 ($\times100$) we average the group scores of each draw. Retrieval and fine-tuning score 69.9 and 73.3 for Qwen3-8B (difference 3.4 [2.9, 4.0]), 72.5 and 73.7 for Llama-3.1-8B (1.1 [0.8, 1.4]), 75.8 and 76.7 for Qwen3.8-27B (1.0 [0.5, 1.5]), 76.7 and 76.4 for Gemma-4-31B ($-$0.3 [$-$0.5, $-$0.0]), and 75.4 and 75.5 for Llama-3.3-70B (0.0 [$-$0.3, 0.3]). Zero-shot Gemini Pro stays above all of them at 77.9.

For the 253 pairs of the 23 zero-shot systems, the test statistic is the difference in chrF++. We compare its absolute magnitude with the centred bootstrap distribution, add one to the numerator and denominator and apply Holm correction across all pairs. The smallest attainable adjusted $p$ is 0.025. Of the 253 differences, 234 are significant at 0.05. Among the exceptions are Gemini Pro against DeepSeek-V4-Pro (0.5 points, $p=0.16$), Qwen3.8-27B against Gemma-4-31B (0.6, $p=0.08$) and the three leading local models against one another ($p=1$). These comparisons are exploratory. Only 25 test chapters contribute to resampling.

\begin{table*}[t]
\centering\small
\setlength{\tabcolsep}{4pt}
\begin{tabular}{@{}lrrrrrr@{}}
\toprule
 & & & \multicolumn{2}{c}{Gemini Pro minus system} & \multicolumn{2}{c}{Index-Translate-35B minus system} \\
\cmidrule(lr){4-5}\cmidrule(lr){6-7}
System & chrF++ & BLEU & $\Delta$ chrF++ & Adj.\ $p$ & $\Delta$ chrF++ & Adj.\ $p$ \\
\midrule
NLLB-200-3.3B & 22.2 [21.5, 22.9] & 2.3 [2.0, 2.6] & 15.1 & 0.025 & 13.1 & 0.025 \\
MADLAD-400-7B-MT & 12.7 [12.3, 13.2] & 0.1 [0.1, 0.2] & 24.5 & 0.025 & 22.6 & 0.025 \\
Hy-MT3-7B & 34.0 [33.2, 34.6] & 7.1 [6.3, 7.7] & 3.3 & 0.025 & 1.4 & 0.025 \\
Xunzi-Qwen1.5-7B & 5.9 [5.3, 6.4] & 0.1 [0.1, 0.1] & 31.4 & 0.025 & 29.4 & 0.025 \\
Aya-23-8B & 12.7 [12.0, 13.4] & 0.5 [0.4, 0.6] & 24.6 & 0.025 & 22.7 & 0.025 \\
Llama-3.1-8B & 29.7 [29.0, 30.4] & 4.6 [4.1, 5.0] & 7.5 & 0.025 & 5.6 & 0.025 \\
Qwen3-8B & 28.9 [28.1, 29.6] & 4.5 [4.0, 5.0] & 8.4 & 0.025 & 6.4 & 0.025 \\
GLM-4-9B & 28.9 [28.0, 29.5] & 4.7 [4.3, 5.1] & 8.4 & 0.025 & 6.5 & 0.025 \\
Gemma-2-9B & 30.1 [29.3, 30.8] & 5.0 [4.6, 5.5] & 7.2 & 0.025 & 5.3 & 0.025 \\
Index-Translate-9B & 35.2 [34.6, 35.7] & 7.4 [6.9, 7.8] & 2.1 & 0.025 & 0.2 & 1.000 \\
Gemma-4-12B & 31.5 [30.7, 32.2] & 5.7 [5.2, 6.1] & 5.7 & 0.025 & 3.8 & 0.025 \\
Qwen3-14B & 31.7 [30.9, 32.4] & 5.7 [5.2, 6.1] & 5.6 & 0.025 & 3.6 & 0.025 \\
Qwen3.8-27B & 34.6 [33.9, 35.3] & 7.4 [6.9, 7.8] & 2.7 & 0.025 & 0.7 & 0.025 \\
Hy-MT3-30B-A3B & 35.2 [34.5, 35.8] & 7.4 [6.8, 8.0] & 2.1 & 0.025 & 0.1 & 1.000 \\
Gemma-4-31B & 34.0 [33.2, 34.7] & 6.8 [6.3, 7.3] & 3.3 & 0.025 & 1.4 & 0.025 \\
Qwen3-32B & 31.5 [30.8, 32.1] & 5.6 [5.1, 6.0] & 5.8 & 0.025 & 3.8 & 0.025 \\
Index-Translate-35B-A3B & 35.3 [34.6, 35.9] & 7.5 [6.8, 8.2] & 1.9 & 0.025 & -- & -- \\
Qwen4-35B-A3B & 33.6 [33.0, 34.1] & 6.0 [5.6, 6.4] & 3.7 & 0.025 & 1.7 & 0.025 \\
Llama-3.3-70B & 33.0 [32.3, 33.6] & 6.2 [5.7, 6.7] & 4.3 & 0.025 & 2.3 & 0.025 \\
Google Translate & 33.2 [32.4, 33.9] & 6.6 [6.0, 7.2] & 4.1 & 0.025 & 2.1 & 0.025 \\
DeepSeek-V4-Pro & 36.8 [36.0, 37.4] & 8.9 [8.3, 9.5] & 0.5 & 0.158 & $-$1.4 & 0.025 \\
Gemini-3.8-Flash & 36.8 [36.1, 37.4] & 8.8 [8.2, 9.3] & 0.5 & 0.040 & $-$1.5 & 0.025 \\
Gemini Pro (latest) & 37.3 [36.4, 38.0] & 9.3 [8.6, 9.8] & -- & -- & $-$1.9 & 0.025 \\
\bottomrule
\end{tabular}
\caption{Zero-shot scores with 95\% chapter bootstrap intervals, and differences from the best system overall and the best system we run locally. Holm correction covers all 253 pairs.}
\label{tab:zs_inference}
\end{table*}
\begin{table*}[t]
\centering\small
\begin{tabular}{@{}llrrr@{}}
\toprule
Model & Condition & chrF++ & BLEU & $\Delta$ chrF++ \\
\midrule
Gemma-4-31B & pivot English & 33.7 [33.0, 34.4] & 6.0 [5.5, 6.5] & $-$0.2 [$-$0.6, 0.2] \\
Gemma-4-31B & pivot Modern Chinese & 33.7 [33.0, 34.3] & 5.6 [5.1, 6.0] & $-$0.3 [$-$0.6, 0.1] \\
Gemma-4-31B & random examples & 35.5 [34.8, 36.1] & 8.2 [7.5, 8.9] & 1.5 [1.2, 1.8] \\
Gemma-4-31B & retrieved examples & 38.7 [37.8, 39.4] & 11.4 [10.4, 12.4] & 4.7 [4.0, 5.4] \\
Llama-3.1-8B & pivot English & 30.5 [29.7, 31.2] & 4.6 [4.1, 5.0] & 0.8 [0.4, 1.1] \\
Llama-3.1-8B & pivot Modern Chinese & 29.0 [28.2, 29.6] & 4.2 [3.7, 4.7] & $-$0.8 [$-$1.1, $-$0.4] \\
Llama-3.1-8B & random examples & 31.0 [30.3, 31.7] & 5.2 [4.6, 5.7] & 1.3 [0.9, 1.6] \\
Llama-3.1-8B & retrieved examples & 35.0 [34.2, 35.7] & 8.8 [8.0, 9.6] & 5.3 [4.7, 5.8] \\
Llama-3.3-70B & pivot English & 33.2 [32.4, 33.9] & 5.9 [5.4, 6.3] & 0.2 [$-$0.2, 0.5] \\
Llama-3.3-70B & pivot Modern Chinese & 32.0 [31.1, 32.7] & 5.5 [5.1, 6.0] & $-$1.0 [$-$1.4, $-$0.7] \\
Llama-3.3-70B & random examples & 33.9 [33.2, 34.5] & 7.0 [6.4, 7.5] & 0.9 [0.6, 1.2] \\
Llama-3.3-70B & retrieved examples & 37.2 [36.4, 37.9] & 10.6 [9.7, 11.4] & 4.2 [3.7, 4.7] \\
Qwen3-8B & pivot English & 31.0 [30.3, 31.7] & 5.4 [4.9, 6.0] & 2.1 [1.7, 2.7] \\
Qwen3-8B & pivot Modern Chinese & 29.7 [28.9, 30.5] & 4.5 [4.1, 5.0] & 0.8 [0.4, 1.4] \\
Qwen3-8B & random examples & 30.2 [29.6, 30.9] & 5.2 [4.8, 5.7] & 1.4 [0.9, 1.9] \\
Qwen3-8B & retrieved examples & 34.4 [33.6, 35.1] & 8.9 [8.0, 9.8] & 5.5 [4.7, 6.3] \\
Qwen3.8-27B & pivot English & 34.4 [33.8, 35.0] & 6.8 [6.2, 7.3] & $-$0.2 [$-$0.6, 0.2] \\
Qwen3.8-27B & pivot Modern Chinese & 34.4 [33.7, 35.0] & 6.4 [5.8, 6.9] & $-$0.2 [$-$0.6, 0.2] \\
Qwen3.8-27B & random examples & 35.3 [34.7, 35.8] & 8.0 [7.3, 8.7] & 0.7 [0.5, 1.0] \\
Qwen3.8-27B & retrieved examples & 38.2 [37.2, 39.0] & 9.1 [7.8, 10.5] & 3.6 [3.0, 4.1] \\
Qwen3-8B & fine-tuned & 37.4 [36.7, 38.0] & 11.8 [10.9, 12.6] & 8.5 [7.8, 9.2] \\
Gemma-4-31B & fine-tuned & 40.5 [39.6, 41.2] & 14.6 [13.6, 15.6] & 6.5 [5.8, 7.2] \\
Llama-3.3-70B & fine-tuned & 38.7 [37.8, 39.5] & 13.2 [12.2, 14.1] & 5.7 [5.2, 6.3] \\
Qwen3.8-27B & fine-tuned & 40.9 [40.1, 41.7] & 15.1 [14.1, 16.0] & 6.3 [5.7, 7.0] \\
Llama-3.1-8B & fine-tuned & 37.2 [36.5, 37.8] & 11.8 [10.9, 12.6] & 7.4 [7.0, 7.9] \\
NLLB-200-3.3B & fine-tuned & 34.9 [34.1, 35.7] & 9.3 [8.5, 10.0] & 12.8 [11.9, 13.6] \\
\bottomrule
\end{tabular}
\caption{Scores of the prompting conditions and of fine-tuning on the full pool, with gains over zero-shot translation and 95\% chapter bootstrap intervals.}
\label{tab:cond_inference}
\end{table*}

\clearpage
\raggedbottom
\section{Prompts}
\label{app:prompts}
Braces denote values filled at runtime. We use a single user message for each generation.

\begin{promptbox}{Direct Translation (also used for LoRA)}
Translate the following Classical Chinese text into Esperanto. Output only the Esperanto translation, without explanations or notes.\par\smallskip
Classical Chinese: \{src\}\par\smallskip
Esperanto:
\end{promptbox}

\begin{promptbox}{Pivot, Stage One (Modern Chinese)}
Translate the following Classical Chinese text into Modern Chinese (现代汉语白话文), in simplified characters. Output only the translation, without explanations or notes.\par\smallskip
Classical Chinese: \{src\}\par\smallskip
Modern Chinese:
\end{promptbox}

\begin{promptbox}{Pivot, Stage One (English)}
Translate the following Classical Chinese text into English. Output only the translation, without explanations or notes.\par\smallskip
Classical Chinese: \{src\}\par\smallskip
English:
\end{promptbox}

\begin{promptbox}{Pivot, Stage Two}
Translate the following \{piv\} text into Esperanto. Output only the Esperanto translation, without explanations or notes.\par\smallskip
\{piv\}: \{src\}\par\smallskip
Esperanto:
\end{promptbox}

In the second stage, \{piv\} is Modern Chinese or English and \{src\} is the first-stage output. If the first stage returns an empty string after cleaning, the script passes the original input instead.

\begin{promptbox}{Few-Shot Translation (Random-5 and Retrieval-5)}
Translate Classical Chinese into Esperanto. Here are example translations by the same translator; follow their style and terminology.\par\smallskip
Classical Chinese: \{example source 1\}\par
Esperanto: \{example translation 1\}\par\smallskip
...\par\smallskip
Now translate the following text. Output only the Esperanto translation, without explanations or notes.\par\smallskip
Classical Chinese: \{src\}\par\smallskip
Esperanto:
\end{promptbox}

Random selection uses a seed formed from the group identifier and requested shot count. BM25 uses $k_1=1.5$ and $b=0.75$. Each distinct query term contributes once. We index Han character unigrams and bigrams for Classical Chinese. We retain the first available example and stop before the next one would exceed the budget (default 4,500 estimated tokens). An example of $C$ Classical Chinese characters and $E$ Esperanto characters costs $1.6C+E/2.3+20$ estimated tokens. Retrieved examples are then reversed to put the closest match next to the query. The suffix 5 denotes the requested maximum. Embedding similarity is the cosine of normalised vectors. Qwen3-Embedding-4B encodes the query with the instruction ``Given a Classical Chinese passage, retrieve passages that are most similar to it in content and wording''. The hybrid sums $1/(60+\mathrm{rank})$ over the top 100 of both rankings.

\begin{promptbox}{Preceding Context}
Translate the following Classical Chinese passage into Esperanto. The text that precedes it in the same chapter is given as context only. Do not translate the context. Output only the Esperanto translation of the passage, without explanations or notes.\par\smallskip
Preceding context: \{preceding groups\}\par\smallskip
Passage to translate: \{src\}\par\smallskip
Esperanto:
\end{promptbox}

The first group of a chapter uses the direct template. For every other group the context is the one, two or four preceding source groups joined in order.

\begin{promptbox}{Subject Restoration by GPT-OSS-120B}
下面是一段先秦文言文。凡是省略了主语的分句，请在该分句的谓语之前用〔〕补出主语，例如〔孟子〕〔王〕〔吾〕〔子〕〔人〕。主语尽量取本段已出现的人物；泛指时用〔人〕之类的词。除插入〔〕及其中的主语外，不得改动、增加或删除任何字符和标点。已有主语的分句不要补。只输出补好主语的文言文，不要解释。\par\smallskip
原文：\{src\}
\end{promptbox}

\begin{promptbox}{Translation of the Restored Source}
Translate the following Classical Chinese text into Esperanto. Subjects that the original leaves implicit have been supplied in brackets 〔〕; translate them as ordinary parts of the text. Output only the Esperanto translation, without explanations or notes.\par\smallskip
Classical Chinese: \{restored src\}\par\smallskip
Esperanto:
\end{promptbox}

\begin{promptbox}{Self-Restoration}
Classical Chinese often leaves the subject of a clause implicit, while Esperanto normally states it. Work in two steps.\par
Step 1: Rewrite the passage in Classical Chinese, inserting each omitted subject in brackets 〔〕 directly before its predicate. Do not change any other character.\par
Step 2: Translate the passage into Esperanto, stating the subjects you supplied.\par
Answer in exactly this format, with no explanations or notes:\par
Restored: <the passage with supplied subjects>\par
Esperanto: <the Esperanto translation>\par\smallskip
Classical Chinese: \{src\}
\end{promptbox}

We score the text after the last ``Esperanto:'' marker; this marker was missing in one of the 4,380 outputs, which we score whole.

\begin{promptbox}{Oracle Pronouns}
Translate the following Classical Chinese text into Esperanto. Output only the Esperanto translation, without explanations or notes.\par
Hint: the published translation of this passage uses these Esperanto subject pronouns: \{pronouns\}.\par\smallskip
Classical Chinese: \{src\}\par\smallskip
Esperanto:
\end{promptbox}

The pronouns are those extracted from the reference as in Section~\ref{sec:results}. The 301 test groups whose reference has no subject pronoun use the direct template.

\begin{promptbox}{Induced Instruction (Rules and Glossary)}
Translate the following Classical Chinese text into Esperanto. Follow the conventions of the published translation, which are described below.\par\smallskip
Conventions:\par
1. Use a formal scholarly tone; write clear Esperanto, avoid archaic particles, double negatives, and prefer concrete verbs (fari, vidi, aŭdi, raporti, agi) and philosophical nouns (virto, bonvoleco, justeco, leĝo, Vojo). Keep active voice.\par
2. Render personal names by pinyin syllables, surname first, capitalized, space before the given name; place honorifics as ordinary nouns before the name (Majstro Mozi, reĝo Wu, duko Gong). Translate feudal ranks as duko, marĉo, princido, sinjorino; keep state names in Chinese, optionally add -regno and -anoj.\par
3. Use the established stable Esperanto equivalents for recurring Chinese terms (e.g., reĝo, land-estro, Ĉiela Filo, virto, Vojo, justeco, bonvoleco, leĝo, normo, milito, respekto, noblulo, etulo).\par
4. Supply omitted subjects: oni for impersonal maxims, li/ŝi for a recently named person, ĝi, la popolo, la reĝo, la majstro, or tiu for abstract agents; render imperatives with vi (direct) or oni (general).\par
5. Divide long Classical clauses into two or more short Esperanto sentences, each ending with a period; insert explicit connectives (kaj, sed, tamen, do, ĉar, tial, por ke, se... tiam, kvankam, post kiam, post, nun, poste).\par
6. Begin enumerations with Unue, Due, Trie...; separate items with commas and place kaj before the final item.\par
7. Direct speech: Nomo diris: "...". Colon follows the reporting verb, opening quote after the colon, closing quote before final punctuation; use single quotes for quotations inside. Indirect speech: estas dirite ke ... without quotes.\par\smallskip
Glossary (use these equivalents when the term occurs):\par
国君、君、王 = reĝo (historical king) / land-estro\par
诸侯 = landestroj\par
天子 = Ĉiela Filo\par
... \textrm{(31 entries)}\par\smallskip
Output only the Esperanto translation, without explanations or notes.\par\smallskip
Classical Chinese: \{src\}\par\smallskip
Esperanto:
\end{promptbox}

The rules and the glossary were written by GPT-OSS-120B and are reproduced without correction. The Rules condition omits the glossary block and the Glossary condition omits the conventions. The glossary contains entries that a reader of Esperanto would question, and we did not edit them.

\begin{promptbox}{LLM Judge}
You will rate a translation from Classical Chinese into Esperanto on three separate scales, each from 1 (worst) to 5 (best). You are given the source and a reference translation by an expert human translator. Use the reference to decide what the source means. It is one correct translation among several: do not lower a rating only because the wording differs from the reference.\par
adequacy: how much of the meaning of the source the translation conveys (1 = none, 3 = the main point with clear errors or omissions, 5 = all of it).\par
fluency: whether the translation is grammatical, natural Esperanto, judged without the source (1 = not Esperanto or unreadable, 3 = understandable with several errors, 5 = flawless).\par
terminology: whether names, titles and philosophical terms are rendered appropriately and consistently (1 = mostly wrong or left untranslated, 5 = all appropriate; give 5 if the passage has none).\par
Answer with a JSON object only, for example \{"adequacy": 3, "fluency": 4, "terminology": 3\}.\par\smallskip
Classical Chinese source: "\{src\}"\par
Reference translation: "\{reference\}"\par
Translation to rate: "\{output\}"\par
Ratings:
\end{promptbox}

\begin{promptbox}{Text-Type Labelling}
你是先秦文献专家。下面是《\{book\}·\{chapter\}》中的一段文言文。请判断【待判断】一段的文体类型。\par\smallskip
文体类型（只能选一个，按这一段本身的主体来判断，不要按全篇来判断）：\par
- argumentation：论说。直接陈述观点、推理、论证；“子墨子言曰”“孟子曰”之后整段都是一个人在讲道理，也算论说。\par
- dialogue：对话。两人或多人的问答、辩论是这一段的主体，说话人有交替。\par
- narrative：叙事或寓言。讲述事件、故事、有情节的比喻；故事里夹有人物对话，仍算叙事。\par
- verse：韵文。诗、赋、歌谣、成相等押韵的文字，或这一段主要是在引用《诗》。\par
- technical：技术或名辩。守城器械、军令、制度的说明，或逻辑定义与命题（如《墨经》）。\par\smallskip
【上文】（只供理解，不用判断）：\{prev\}\par
【待判断】：\{text\}\par\smallskip
只输出一个 JSON 对象，不要其他文字：\par
\{"type": "五个英文类型之一", "confidence": "high 或 medium 或 low"\}
\end{promptbox}

For type labelling, groups are ordered by natural identifier order and the context is the preceding group within the chapter. At the start of a chapter the placeholder is （无，这是本篇的开头）. The classifier runs at temperature zero.

\begin{promptbox}{Xunzi-Qwen1.5-7B (Completion Prompt)}
将下列文言文翻译成世界语，只写译文。\par
文言文：\{src\}\par
世界语：
\end{promptbox}

MADLAD receives the Esperanto target tag, a space and the source.

\end{document}